\pdfoutput=1
\documentclass[10pt,twocolumn,letterpaper]{article}
\usepackage[pagenumbers]{cvpr}

\usepackage{cuted} %

\usepackage{currfile} %

\usepackage{caption} %

\DeclareSymbolFont{operators}{OT1}{ptm}{m}{n}
\SetSymbolFont{operators}{bold}{OT1}{ptm}{b}{n}
\DeclareMathAlphabet{\mathbf}{OT1}{ptm}{b}{n}
\DeclareMathSymbol{.}{\mathord}{operators}{"2E}
\DeclareSymbolFont{cmgreek}{OT1}{cmr}{m}{n}
\DeclareMathSymbol{\Gamma}{\mathalpha}{cmgreek}{"00}
\DeclareMathSymbol{\Delta}{\mathalpha}{cmgreek}{"01}
\DeclareMathSymbol{\Theta}{\mathalpha}{cmgreek}{"02}
\DeclareMathSymbol{\Lambda}{\mathalpha}{cmgreek}{"03}
\DeclareMathSymbol{\Xi}{\mathalpha}{cmgreek}{"04}
\DeclareMathSymbol{\Pi}{\mathalpha}{cmgreek}{"05}
\DeclareMathSymbol{\Sigma}{\mathalpha}{cmgreek}{"06}
\DeclareMathSymbol{\Upsilon}{\mathalpha}{cmgreek}{"07}
\DeclareMathSymbol{\Phi}{\mathalpha}{cmgreek}{"08}
\DeclareMathSymbol{\Psi}{\mathalpha}{cmgreek}{"09}
\DeclareMathSymbol{\Omega}{\mathalpha}{cmgreek}{"0A}

\usepackage{colortbl}
\definecolor{oursrow}{HTML}{FFF1D6}
\newcommand{\oursrow}{\rowcolor{oursrow}}
\newcommand{\hide}[1]{}

\usepackage{xspace}
\usepackage{pifont}
\newcommand{\cmark}{\ding{51}}
\newcommand{\xmark}{\ding{55}}
\newcommand{\method}{\mbox{X-Net}\xspace}

\usepackage[nohyperlinks]{acronym}

\newcommand{\img}{I}                          %
\newcommand{\intr}{K}                         %
\newcommand{\pose}{P}                         %
\newcommand{\rot}{R}                          %
\newcommand{\trans}{\mathbf{t}}               %
\newcommand{\SEthree}{\mathrm{SE}(3)}         %
\newcommand{\SOthree}{\mathrm{SO}(3)}         %
\newcommand{\solver}{g}                       %

\newcommand{\state}{x}                        %
\newcommand{\statehat}{\hat{x}}               %
\newcommand{\noisy}[1]{z_{#1}}                %
\newcommand{\noise}{\epsilon}                 %
\newcommand{\gauss}{\mathcal{N}(0,\mathbf{I})}%
\newcommand{\vel}{v}                          %
\newcommand{\net}{f_\theta}                   %
\newcommand{\dens}{p_\theta}                  %
\newcommand{\Lflow}{\mathcal{L}_{\text{flow}}}%
\newcommand{\Lcode}{\mathcal{L}_{\text{code}}}%
\newcommand{\mask}{M}                         %
\newcommand{\lossw}{\lambda}                  %

\newcommand{\coord}{O}                        %
\newcommand{\tent}{T}                         %
\newcommand{\code}[1]{c_{#1}}                 %

\newcommand{\mergerad}{\tau}                  %

\acrodef{PnP}{Perspective-$n$-Point}
\acrodef{PBR}{physically based rendering}
\acrodef{VSD}{Visible Surface Discrepancy}
\acrodef{MSSD}{Maximum Symmetry-Aware Surface Distance}
\acrodef{MSPD}{Maximum Symmetry-Aware Projection Distance}
\acrodef{MSD}{Maximal Surface Distance}
\acrodef{MPD}{Maximum Projective Distance}

\usepackage{tikz}
\usetikzlibrary{positioning,arrows.meta,fit,backgrounds,calc,shapes.geometric}

\makeatletter
\renewcommand\paragraph{\@startsection{paragraph}{4}{\z@}%
  {4pt \@plus 1pt \@minus 1pt}{-1em}{\normalfont\normalsize\bfseries}}
\makeatother
\definecolor{cvprblue}{rgb}{0.21,0.49,0.74}
\usepackage[pagebackref,breaklinks,colorlinks,allcolors=cvprblue]{hyperref}

\title{X-Net: Generative Dense Correspondences for Ambiguity-Aware 6D Object Pose Distributions}

\makeatletter
\patchcmd{\@maketitle}{\vskip .375in}{\vskip -.35in}{}{\errmessage{title patch 1 failed}}
\patchcmd{\@maketitle}{\vspace*{24pt}}{\vspace*{10pt}}{}{\errmessage{title patch 2 failed}}
\patchcmd{\@maketitle}{\vspace*{12pt}}{\vspace*{0pt}}{}{\errmessage{title patch 3 failed}}
\makeatother
\author{
Sebastian Jung$^{1,3}$ \quad
Yasin Kirschstein$^{2}$ \quad
Maximilian Ulmer$^{1}$ \\
Benjamin Busam$^{2,4}$ \quad
Rudolph Triebel$^{3,1}$ \quad
Maximilian Durner$^{1}$ \\[6pt]
{\small $^{1}$German Aerospace Center (DLR) \quad
$^{2}$Technical University of Munich \quad
$^{3}$Karlsruhe Institute of Technology \quad
$^{4}$MCML} \\[2pt]
{\small\tt \{Sebastian.Jung, Maximilian.Ulmer, Rudolph.Triebel, Maximilian.Durner\}@dlr.de}
}

\begin{document}
\twocolumn[{\renewcommand\twocolumn[1][]{#1}\maketitle\begin{center}
\captionsetup{type=figure}
\includegraphics[height=2.4in]{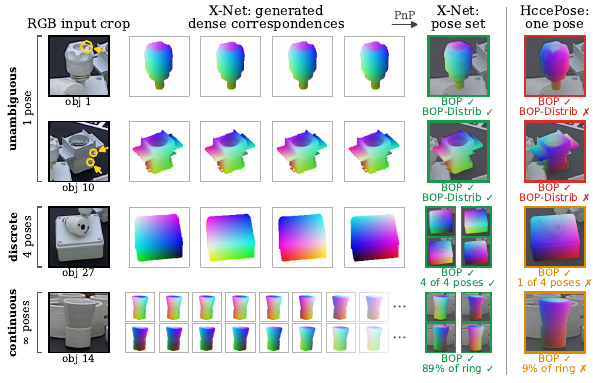}\hfill
\includegraphics[height=2.4in]{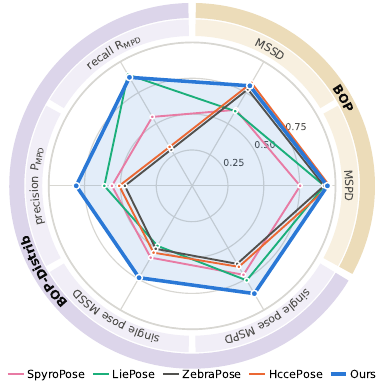}
\captionof{figure}{\textbf{Pose distributions from generated dense correspondences.} \textit{Left:} Dense correspondence maps sampled by \method on T-LESS, and the
poses from PnP. When a visible feature fixes the pose (circled in orange), the
samples collapse to a single valid mode, while HccePose~\cite{wang2025hccepose} returns a symmetric copy
that BOP~\cite{hodan2024bop} accepts but BOP-Distrib~\cite{meden2026bopdistrib} rules out (red). Under a discrete or continuous symmetry,
\method recovers all four poses and $89\%$ of the ring, where HccePose returns a single one
(amber).
\textit{Right:} RGB methods on T-LESS under BOP and
BOP-Distrib. Single-pose methods lead BOP but recover few of the
BOP-Distrib valid poses, while distribution methods recover them at a cost in accuracy; \method is first or
second on every axis.}
\label{fig:teaser}
\end{center}
\vspace{0em}
}]
\begin{abstract}
Estimating 6D object poses from a single RGB image is inherently ambiguous under geometric symmetry, partial occlusion, or unobservable features.
While state-of-the-art pose estimators deliver high precision on standard benchmarks, they predict a single hypothesis, rely on explicit symmetry annotations during training, and commit to one pose when key features are unobservable. Conversely, multi-modal distribution models offer high recall but suffer from low precision. We present \method, a generative network for model-based 6D pose estimation from RGB images that bridges this gap. 
Rather than modeling each pixel's correspondences independently or operating directly in $\SEthree$, \method learns a joint distribution over complete dense surface-coordinate maps and object masks. Each sample, a correspondence hypothesis over all pixels, is mapped to a pose via \ac{PnP}, allowing repeated sampling to naturally recover the underlying pose distribution without explicit symmetry supervision during training.
On BOP-Distrib's per-image ground truth for T-LESS, \method's single-pose variant ranks first among RGB methods, and its sample set reaches higher precision than other distribution methods while maintaining competitive recall. Across the seven BOP-core datasets, \method achieves the best mean Average Recall (AR) among PBR-trained RGB methods, with and without depth refinement. Project page: \href{https://sebastian-jung.github.io/x-net/}{sebastian-jung.github.io/x-net}.
\end{abstract}
\section{Introduction}
\label{sec:intro}

Estimating the 6D pose of an object from a single RGB image is inherently ill-posed under visual ambiguities caused by severe occlusion, symmetric geometry, or uninformative viewpoints. In such scenarios, a spectrum of candidate poses can equally well explain the input observation. Crucially, the extent of pose ambiguity is view-dependent: an object feature obscured in one frame may become fully discriminating in another.

Standard evaluation benchmarks like BOP~\cite{hodan2024bop} evaluate predictions against fixed lists of object-level geometric symmetries, accepting any pre-cataloged canonical transform regardless of whether the image provides sufficient evidence to disambiguate it. Consequently, state-of-the-art architectures~\cite{su2022zebrapose, wang2025hccepose} are trained to collapse symmetric poses into a single deterministic representative. 

To address this limitation, BOP-Distrib~\cite{meden2026bopdistrib, meden2026bopdistribpp} replaces static, geometry-only symmetry lists with image-specific ground-truth pose distributions. By isolating only the candidate poses that are physically supported by visible surface features, it penalizes methods that rely on canonical shortcuts. Under this realistic evaluation, top-performing deterministic networks experience severe performance drops. Conversely, RGB distribution models~\cite{haugaard2023spyropose, hsiao2024ambiguity, brazi2025corr2distrib} successfully recover multi-modal pose hypotheses but at low precision, trailing deterministic architectures on standard single-pose metrics~\cite{meden2026bopdistrib, meden2026bopdistribpp}.

In this work, we demonstrate that a single generative framework can excel at both single-pose estimation precision and multi-modal distribution modeling. We formulate 6D pose prediction via conditional flow matching~\cite{lipman2023flowmatching, li2025jit} over jointly generated correspondences alongside amodal and visible masks from a single image crop. Each generated correspondence map is mapped to a 6D pose via \ac{PnP}~\cite{terzakis2020sqpnp}.
By avoiding pose canonicalization during training, the model is exposed to alternative dense correspondence assignments under visual similarities, allowing continuous flow sampling to capture underlying multi-modal pose distributions without explicit symmetry supervision (\cref{fig:teaser}).
The resulting samples serve a dual purpose: selecting the draw with the most \ac{PnP} inliers delivers a high-precision single-pose estimate for standard BOP evaluation, while clustering them into weighted modes captures the full pose distribution for BOP-Distrib. Furthermore, the predicted visible mask enables direct depth refinement without requiring auxiliary neural networks.
Despite its generative formulation, \method maintains a competitive runtime by operating with only $6$ Heun steps by default, bypassing the computational burden typical of iterative diffusion models.

\noindent In summary, our main contributions are:
\begin{itemize}
    \item \method, a flow-matching generative framework for object pose estimation that jointly predicts dense correspondences alongside amodal and visible masks from RGB images, capturing view-dependent ambiguities without relying on explicit symmetry or ambiguity annotations (\cref{sec:method}).
    \item A sampling strategy that extracts both accurate single-pose estimates and multi-modal pose distributions from a single model (\cref{sec:exp_protocol}).
    \item Experimental evidence that one model serves both regimes: on BOP-Distrib, its sample set reaches the highest precision among distribution methods at competitive recall, while its single pose achieves the best mean AR among PBR-trained RGB methods across the seven BOP-core datasets, with and without depth refinement (\cref{sec:exp_bopdistrib,sec:exp_bop}).
\end{itemize}
\section{Related Work}
\label{sec:related}

\begin{figure*}[t]
\centering
\begin{tikzpicture}[
  font=\scriptsize, >={Stealth[length=3.2pt,width=3pt]}, line width=0.45pt,
  op/.style={draw=#1!60!black, fill=#1!8, rounded corners=1.5pt, align=center,
             inner sep=2.5pt, minimum height=0.6cm, text=black!85},
  op/.default=gray,
  enc/.style={draw=#1!60!black, fill=#1!8, trapezium, trapezium angle=74,
              shape border rotate=270, align=center, inner sep=1pt,
              minimum height=1.3cm, minimum width=1.05cm, text=black!85},
  img/.style={inner sep=0pt, draw=black!40, line width=0.35pt},
  lbl/.style={align=center, text=black!65, inner sep=1pt, font=\lblsize},
  dimn/.style={text=black!55, font=\lblsize, inner sep=1pt},
  tag/.style={font=\lblsize\bfseries, text=black!55, inner sep=0pt},
  ar/.style={->, draw=black!60},
  hd/.style={font=\footnotesize\bfseries, anchor=west, inner sep=0pt},
]
\providecommand{\lblsize}{\fontsize{6.5}{7.5}\selectfont}%
\colorlet{cImg}{blue}\colorlet{cSt}{green!50!black}\colorlet{cTr}{violet}
\colorlet{cS}{red!70!black}\colorlet{mA}{blue!75!black}\colorlet{mB}{orange!90!black}
\newcommand{\tokgrid}[3]{%
  \begin{scope}[shift={#1}]
    \foreach \i in {0,...,3}{\foreach \j in {0,...,3}{
      \draw[#2!60!black, fill=#2!20, line width=0.25pt] (\i*0.14-0.27, \j*0.14-0.27) rectangle ++(0.12,0.12);}}
    \coordinate (#3) at (0,0);
  \end{scope}}

\node[hd] at (0, 0.05) {(a) X-Net architecture};
\def\yI{-1.15}\def\yS{-3.05}\def\yM{-2.1}
\def\xV{3.63}\def\xC{5.12}\def\xG{6.32}\def\xCat{7.55}\def\xL{8.88}\def\xT{11.1}\def\xU{13.56}

\node[tag] at (0.65, -0.38) {INPUT};
\node[img] (crop) at (0.65, \yI) {\includegraphics[width=1.15cm]{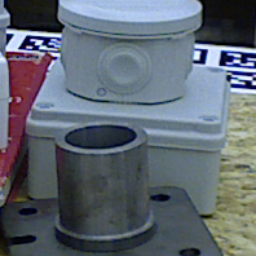}};
\node[lbl, below=1.5pt of crop] {image crop $\img$\\[-0.5pt]$256{\times}256{\times}3$};
\node[img] (z2) at (0.77, \yS-0.12) {\includegraphics[width=1.0cm]{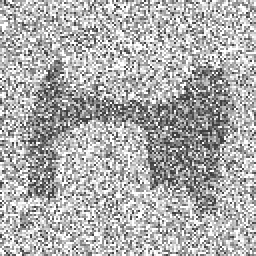}};
\node[img] (z1) at (0.71, \yS-0.06) {\includegraphics[width=1.0cm]{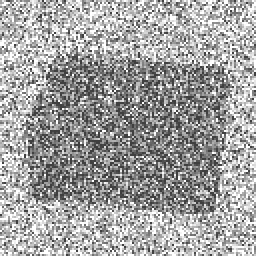}};
\node[img] (z0) at (0.62, \yS) {\includegraphics[width=1.0cm]{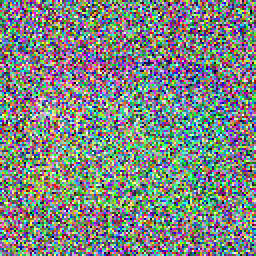}};
\node[lbl, anchor=north] at (0.85, \yS-0.66) {noisy state $\noisy{t}$\\[-0.5pt]$128{\times}128{\times}5$};

\begin{scope}[on background layer]
  \node[draw=black!22, fill=black!2.5, rounded corners=3pt, fit={(1.55,-0.25) (14.55,-4.14)}, inner sep=0pt] {};
\end{scope}
\node[tag, fill=white, draw=black!35, line width=0.4pt, rounded corners=2pt, inner sep=2.5pt]
  at (8.05, -0.25) {DENOISER $\net(\noisy{t},\,t,\,\img)$};

  \node[inner sep=0pt, minimum width=0.7cm, minimum height=0.7cm] (pI) at (2.15,\yI) {};
  \foreach \q in {0,...,3}{\foreach \r in {0,...,3}{
    \begin{scope}
      \clip ($(pI.south west)+(\q*0.7/4+0.02, \r*0.7/4+0.02)$) rectangle ++(0.7/4-0.04, 0.7/4-0.04);
      \node[inner sep=0pt] at (pI.center) {\includegraphics[width=0.7cm]{figures/method/crop_cond.png}};
    \end{scope}
    \draw[black!45, line width=0.25pt]
      ($(pI.south west)+(\q*0.7/4+0.02, \r*0.7/4+0.02)$) rectangle ++(0.7/4-0.04, 0.7/4-0.04);}}
\node[dimn, anchor=north, align=center] at (2.15, \yI-0.62) {$16{\times}16$\,px\\[-1pt]patches};
\node[enc=cImg, minimum width=0.9cm, minimum height=1.15cm] (dino) at (\xV, \yI) {ViT};
\node[dimn, anchor=north, align=center] at (\xV, \yI-0.62) {pretrained,\\[-1pt]fine-tuned};
\tokgrid{(\xG,\yI)}{cImg}{gI}
\draw[ar] (crop) -- (pI);
\draw[ar] (pI) -- (dino);
\node[op=cImg] (cv) at (\xC, \yI) {$1{\times}1$ conv};
\node[dimn, anchor=north, align=center] at (\xC, \yI-0.62) {$768\!\to\!512$};
\draw[ar] (dino.east) -- (cv.west);
\draw[ar] (cv.east) -- (\xG-0.35,\yI);
\node[dimn, anchor=south, align=center] at (\xG, \yI+0.32) {$16{\times}16$\\[-1pt]image tokens};
  \node[inner sep=0pt, minimum width=0.7cm, minimum height=0.7cm] (pS2) at (2.27,\yS-0.16) {};
  \foreach \q in {0,...,3}{\foreach \r in {0,...,3}{
    \begin{scope}
      \clip ($(pS2.south west)+(\q*0.7/4+0.02, \r*0.7/4+0.02)$) rectangle ++(0.7/4-0.04, 0.7/4-0.04);
      \node[inner sep=0pt] at (pS2.center) {\includegraphics[width=0.7cm]{figures/method/state_2_modal.png}};
    \end{scope}
    \draw[black!45, line width=0.25pt]
      ($(pS2.south west)+(\q*0.7/4+0.02, \r*0.7/4+0.02)$) rectangle ++(0.7/4-0.04, 0.7/4-0.04);}}
  \node[inner sep=0pt, minimum width=0.7cm, minimum height=0.7cm] (pS1) at (2.19,\yS-0.08) {};
  \foreach \q in {0,...,3}{\foreach \r in {0,...,3}{
    \begin{scope}
      \clip ($(pS1.south west)+(\q*0.7/4+0.02, \r*0.7/4+0.02)$) rectangle ++(0.7/4-0.04, 0.7/4-0.04);
      \node[inner sep=0pt] at (pS1.center) {\includegraphics[width=0.7cm]{figures/method/state_2_amodal.png}};
    \end{scope}
    \draw[black!45, line width=0.25pt]
      ($(pS1.south west)+(\q*0.7/4+0.02, \r*0.7/4+0.02)$) rectangle ++(0.7/4-0.04, 0.7/4-0.04);}}
  \node[inner sep=0pt, minimum width=0.7cm, minimum height=0.7cm] (pS) at (2.11,\yS) {};
  \foreach \q in {0,...,3}{\foreach \r in {0,...,3}{
    \begin{scope}
      \clip ($(pS.south west)+(\q*0.7/4+0.02, \r*0.7/4+0.02)$) rectangle ++(0.7/4-0.04, 0.7/4-0.04);
      \node[inner sep=0pt] at (pS.center) {\includegraphics[width=0.7cm]{figures/method/state_2.png}};
    \end{scope}
    \draw[black!45, line width=0.25pt]
      ($(pS.south west)+(\q*0.7/4+0.02, \r*0.7/4+0.02)$) rectangle ++(0.7/4-0.04, 0.7/4-0.04);}}
\node[dimn, anchor=north, align=center] at (2.2, \yS-0.53) {$8{\times}8$\,px\\[-1pt]patches};
\node[op=cSt] (pe) at (\xV, \yS) {linear};
\node[op=cSt] (pe2) at (\xC, \yS) {linear};
\node[dimn, anchor=north, align=center] at (\xV, \yS-0.53) {per patch\\[-1pt]$320\!\to\!256$};
\node[dimn, anchor=north, align=center] at (\xC, \yS-0.53) {$256\!\to\!512$};
\tokgrid{(\xG,\yS)}{cSt}{gS}
\draw[ar] (z0) -- (pS);
\draw[ar] (pS2.east |- pS.east) -- (pe);
\draw[ar] (pe.east) -- (pe2.west);
\draw[ar] (pe2.east) -- (\xG-0.35,\yS);
\node[dimn, anchor=north, align=center] at (\xG, \yS-0.32) {$16{\times}16$\\[-1pt]state tokens};

\node[op] (cat) at (\xCat, \yM) {concat};
\draw[ar] (\xG+0.35,\yI) -| (cat.north);
\draw[ar] (\xG+0.35,\yS) -| (cat.south);

\node[draw=cTr!60!black, fill=cTr!6, rounded corners=2pt, minimum width=2.95cm,
      minimum height=1.62cm] (tr0) at (\xT, \yM) {};
\node[dimn, anchor=north] at (\xT, \yM+0.79) {transformer block, width $512$};
\node[font=\scriptsize\bfseries, text=cTr!70!black, anchor=south east] at (\xT+1.48, \yM+0.82) {$\times6$};
\node[draw=cTr!60!black, fill=white, rounded corners=1.5pt, minimum width=1.4cm,
      minimum height=0.95cm] (att) at (\xT-0.62, \yM-0.12) {};
\node[font=\lblsize, text=black!80, anchor=north] at (att.north) {self-attention};
\foreach \i in {0,...,3}{
  \draw[cTr!60!black, fill=cTr!20, line width=0.25pt] (\xT-1.06+0.25*\i, \yM-0.47) rectangle ++(0.14,0.14);}
\foreach \a/\b in {0/1, 0/2, 0/3, 1/2, 1/3, 2/3}{
  \draw[cTr!70!black, line width=0.3pt] (\xT-0.99+0.25*\a, \yM-0.33) to[out=75, in=105] (\xT-0.99+0.25*\b, \yM-0.33);}
\node[draw=cTr!60!black, fill=white, rounded corners=1.5pt, minimum width=0.72cm,
      minimum height=0.95cm, font=\lblsize, text=black!80] (mlp) at (\xT+0.98, \yM-0.12) {MLP};
\draw[ar] (att) -- (mlp);
\path let \p1 = (cat.east), \p2 = (tr0.west) in
  node[op] (fuse) at ({(\x1+\x2)/2}, \yM) {linear};
\node[dimn, anchor=north] at ([yshift=-1pt]fuse.south) {$1024\!\to\!512$};
\draw[ar] (cat) -- (fuse);
\draw[ar] (fuse) -- (tr0);
\node[op, minimum height=0.45cm] (tem) at (\xT, -3.55) {time $t$};
\draw[ar] (tem) -- node[dimn, right] {adaLN} (tr0.south);

\node[op] (unp) at (\xU, \yM) {linear +\\unpatchify};
\draw[ar] (tr0) -- (unp);

\node[tag, anchor=west] at (14.85, -0.38) {OUTPUT: clean state $\statehat$};
\node[inner sep=0pt] (oxyz_raw) at (15.3, -1.0) {\includegraphics[width=0.85cm]{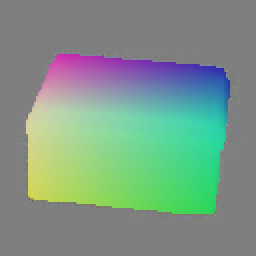}};
\draw[black!40, line width=0.35pt] (oxyz_raw.south west) rectangle (oxyz_raw.north east);
\node[lbl, anchor=west, align=left] at (15.77, -1.0) {coordinates\\[0.5pt]$\hat{\coord}$};
\node[inner sep=0pt] (oamodal) at (15.3, -2.1) {\includegraphics[width=0.85cm]{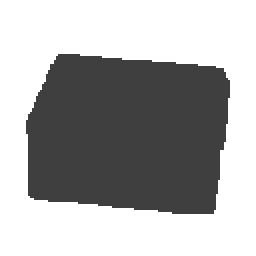}};
\draw[black!40, line width=0.35pt] (oamodal.south west) rectangle (oamodal.north east);
\node[lbl, anchor=west, align=left] at (15.77, -2.1) {amodal mask\\[0.5pt]$\hat{\mask}_{\text{amodal}}$};
\node[inner sep=0pt] (omodal) at (15.3, -3.2) {\includegraphics[width=0.85cm]{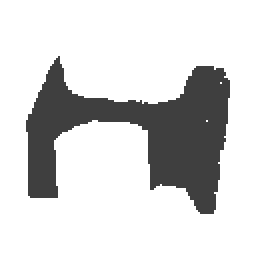}};
\draw[black!40, line width=0.35pt] (omodal.south west) rectangle (omodal.north east);
\node[lbl, anchor=west, align=left] at (15.77, -3.2) {visible mask\\[0.5pt]$\hat{\mask}_{\text{vis}}$};
\draw[ar] (unp.east) -- ++(0.45,0) |- (oxyz_raw.west);
\draw[ar] (unp.east) -- (oamodal.west);
\draw[ar] (unp.east) -- ++(0.45,0) |- (omodal.west);

\node[draw=cS!70, fill=cS!5, rounded corners=2pt, align=left, text=black!80, anchor=east,
      inner sep=2.5pt] (heun) at (17.35, -4.35)
  {\textbf{Sampling}: Heun step $\noisy{t}\to \noisy{t'}$ along $\vel=(\statehat-\noisy{t})/(1-t)$};
\draw[ar, draw=cS] (omodal.south) -- (omodal.south |- heun.north);
\draw[ar, draw=cS] (heun.west) -- (0.0,-4.35) |- (z2.west);
\node[lbl, text=cS!90, fill=white, inner sep=2pt] at (6.6, -4.35)
  {$\noisy{t'}$ is the next input; $6$ steps take $\noisy{0}=\noise\sim\gauss$ to a draw $\state=\noisy{1}$};

\def\yb{-5.45}
\node[hd] at (0, -4.85) {(b) Sampling: object surface and masks};
\node[lbl, anchor=east] at (0.95, \yb-0.66*0) {coordinates};
\node[inner sep=0pt] (s00) at (1.35+0.8*0, \yb-0.66*0) {\includegraphics[width=0.6cm]{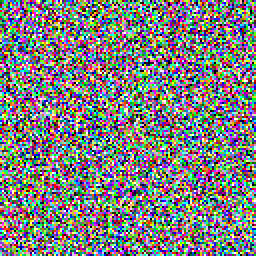}};
\node[inner sep=0pt] (s01) at (1.35+0.8*1, \yb-0.66*0) {\includegraphics[width=0.6cm]{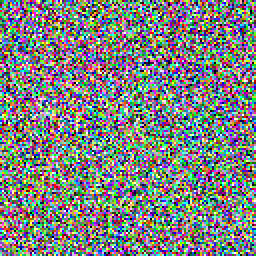}};
\node[inner sep=0pt] (s02) at (1.35+0.8*2, \yb-0.66*0) {\includegraphics[width=0.6cm]{figures/method/state_2.png}};
\node[inner sep=0pt] (s03) at (1.35+0.8*3, \yb-0.66*0) {\includegraphics[width=0.6cm]{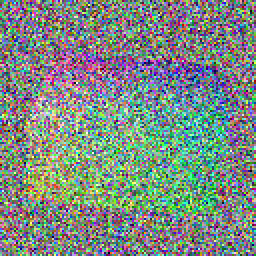}};
\node[inner sep=0pt] (s04) at (1.35+0.8*4, \yb-0.66*0) {\includegraphics[width=0.6cm]{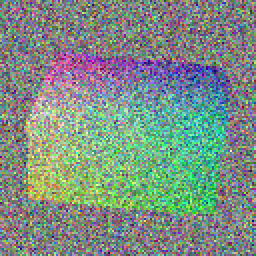}};
\node[inner sep=0pt] (s05) at (1.35+0.8*5, \yb-0.66*0) {\includegraphics[width=0.6cm]{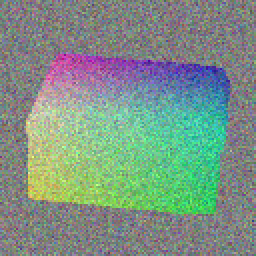}};
\node[lbl, anchor=east] at (0.95, \yb-0.66*1) {amodal};
\node[inner sep=0pt] (s10) at (1.35+0.8*0, \yb-0.66*1) {\includegraphics[width=0.6cm]{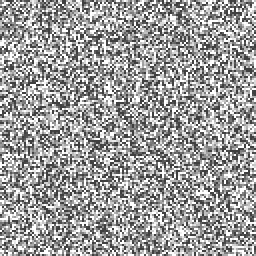}};
\node[inner sep=0pt] (s11) at (1.35+0.8*1, \yb-0.66*1) {\includegraphics[width=0.6cm]{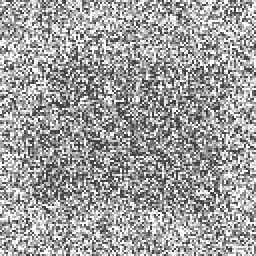}};
\node[inner sep=0pt] (s12) at (1.35+0.8*2, \yb-0.66*1) {\includegraphics[width=0.6cm]{figures/method/state_2_amodal.png}};
\node[inner sep=0pt] (s13) at (1.35+0.8*3, \yb-0.66*1) {\includegraphics[width=0.6cm]{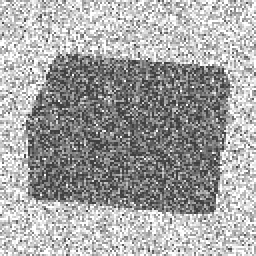}};
\node[inner sep=0pt] (s14) at (1.35+0.8*4, \yb-0.66*1) {\includegraphics[width=0.6cm]{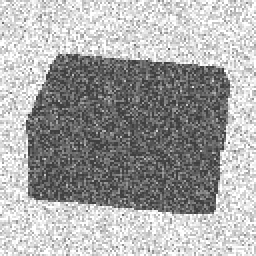}};
\node[inner sep=0pt] (s15) at (1.35+0.8*5, \yb-0.66*1) {\includegraphics[width=0.6cm]{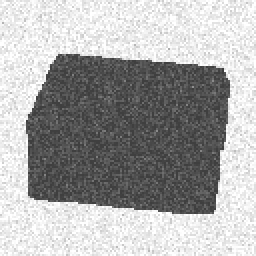}};
\node[lbl, anchor=east] at (0.95, \yb-0.66*2) {visible};
\node[inner sep=0pt] (s20) at (1.35+0.8*0, \yb-0.66*2) {\includegraphics[width=0.6cm]{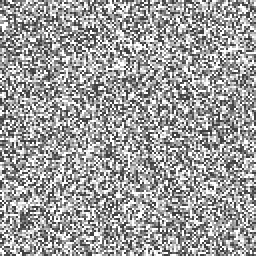}};
\node[inner sep=0pt] (s21) at (1.35+0.8*1, \yb-0.66*2) {\includegraphics[width=0.6cm]{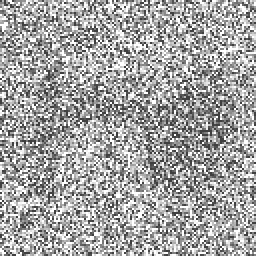}};
\node[inner sep=0pt] (s22) at (1.35+0.8*2, \yb-0.66*2) {\includegraphics[width=0.6cm]{figures/method/state_2_modal.png}};
\node[inner sep=0pt] (s23) at (1.35+0.8*3, \yb-0.66*2) {\includegraphics[width=0.6cm]{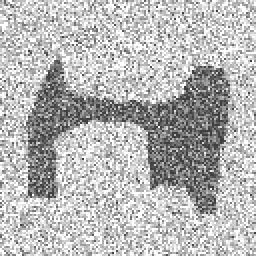}};
\node[inner sep=0pt] (s24) at (1.35+0.8*4, \yb-0.66*2) {\includegraphics[width=0.6cm]{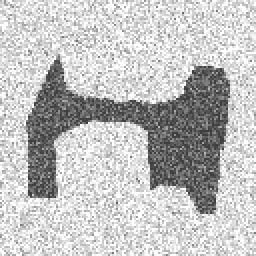}};
\node[inner sep=0pt] (s25) at (1.35+0.8*5, \yb-0.66*2) {\includegraphics[width=0.6cm]{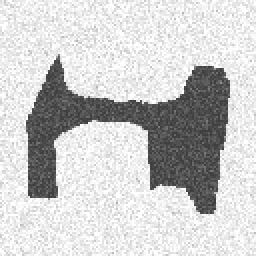}};
\node[inner sep=0pt] (s06) at (1.35+0.8*6, \yb-0.66*0) {\includegraphics[width=0.6cm]{figures/method/draw0_xyz_raw.png}};
\node[inner sep=0pt] (s16) at (1.35+0.8*6, \yb-0.66*1) {\includegraphics[width=0.6cm]{figures/method/draw0_amodal.png}};
\node[inner sep=0pt] (s26) at (1.35+0.8*6, \yb-0.66*2) {\includegraphics[width=0.6cm]{figures/method/draw0_modal.png}};
\foreach \i/\tl in {0/0, 1/\frac16, 2/\frac26, 3/\frac36, 4/\frac46, 5/\frac56} {
  \node[dimn, anchor=north] at (1.35+0.8*\i, \yb-1.64) {$\tl$};
}
\node[dimn, anchor=north] at (1.35+0.8*6, \yb-1.64) {draw $\state$};
\node[dimn, anchor=north east] at (0.95, \yb-1.64) {$t$};
\draw[ar, draw=cS] (1.05, \yb-2.32) -- node[lbl, text=cS, fill=white, inner sep=1.5pt] {Heun steps} (6.15, \yb-2.32);

\node[hd] at (7.95, -4.85) {(c) From draws to a 6D pose distribution};
\input{figures/method/draw_tiles.tex}
\node[lbl, anchor=north] at (9.19, -7.06) {multiple draws from\\independent noise};
\draw[ar, draw=black!40, densely dashed] (s06.east) to[out=0, in=180] (d0.west);
\node[op, minimum width=1.55cm] (pnp) at ({(10.5 + 15.7 - 3.05/2)/2}, -6.06) {PnP + RANSAC\\on amodal mask};
\draw[ar] (10.5,-6.06) -- (pnp.west);
\node[inner sep=0pt] (fr) at (15.7, -5.95) {\includegraphics[width=3.05cm]{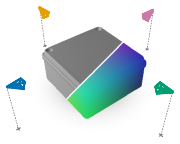}};
\draw[ar] (pnp.east) -- (fr.west |- pnp.east);
\node[lbl, anchor=north] at ([yshift=1pt]fr.south) {generated poses};
\end{tikzpicture}
\caption{\textbf{\method Overview.} \textit{(a)} The network denoises a multichannel state comprising dense 2D--3D correspondences, an amodal mask, and a visible mask, conditioned on image features from DINOv3~\cite{simeoni2025dinov3}. \textit{(b)} Noise is iteratively integrated into a self-consistent state sample via flow matching. \textit{(c)} PnP lifting on individual amodal masks yields a multi-modal pose distribution; independent draws naturally capture equivalent modes under viewpoint-induced ambiguity (in this example, 4-fold symmetry on T-LESS).}
\label{fig:method}
\end{figure*}

\paragraph{Single-Pose Correspondence Methods.}
\label{sec:related_single}
Many top-performing methods on the BOP benchmark~\cite{hodan2020bop, sundermeyer2023bop, hodan2024bop} predict dense 2D--3D correspondences within detected crops and solve for the pose with \ac{PnP}: per-pixel surface coordinates (CDPN~\cite{li2019cdpn}, Pix2Pose~\cite{park2019pix2pose}), hierarchical surface codes (ZebraPose~\cite{su2022zebrapose}, HccePose~\cite{wang2025hccepose}), or coordinate maps from which the pose is regressed directly (GDR-Net~\cite{wang2021gdrnet}, GDRNPP~\cite{liu2025gdrnpp}). Render-and-compare methods refine a pose iteratively (CosyPose~\cite{labbe2020cosypose}, FoundationPose~\cite{wen2024foundationpose}). For symmetric objects, these methods make the training target single-valued with annotated symmetries, by minimizing losses over the symmetry group~\cite{park2019pix2pose, labbe2020cosypose, wang2021gdrnet}, enforcing canonical rotation mappings~\cite{pitteri2019symmetries}, or replacing each symmetric training pose by its equivalent closest to the identity (ZebraPose, HccePose). Each network is thus trained to predict one canonical answer, and image-specific ambiguity is not represented in its output.

\paragraph{Distributions over Poses.}
\label{sec:related_pose}
Pose distributions have been modeled directly on the rotation or pose group, first for rotations with parametric densities~\cite{prokudin2018dds, gilitschenski2020bingham, mohlin2020matrixfisher, yin2023rotlaplace}, implicit densities~\cite{murphy2021ipdf, hofer2023hyperposepdf, klee2023i2s}, or normalizing flows~\cite{liu2023nfso3}. SpyroPose~\cite{haugaard2023spyropose} discretizes $\SEthree$ in a hierarchical pyramid, and LiePose~\cite{hsiao2024ambiguity} applies score-based diffusion on $\SEthree$ to single RGB images. Flow matching has since been applied as well: SE(3)-PoseFlow~\cite{jin2025poseflow} and FunFlow6D~\cite{hamza2026funflow6d} model pose distributions, and Flose~\cite{hamza2026flose} estimates a single pose, all from RGB-D input. Other diffusion models target category-level poses (GenPose~\cite{zhang2023genpose}) or point-cloud particle sampling~\cite{moller2024particle}. In these methods the pose is the generated or scored variable, so the dense 2D--3D correspondences on which the leading single-pose methods rely are not part of the modeled distribution.

\paragraph{Distributions over Correspondences.}
\label{sec:related_corr}
A second line of work keeps the correspondence-plus-\ac{PnP} pipeline and models ambiguity per pixel. EPOS~\cite{hodan2020epos} predicts at each pixel a probability over surface fragments and a 3D location on each fragment, and fits the poses of object instances with a robust PnP-RANSAC variant. SurfEmb~\cite{haugaard2022surfemb} learns continuous correspondence distributions over the object surface with a contrastive loss, samples pose hypotheses from them, and refines the best-scoring hypothesis into a single pose. Corr2Distrib~\cite{brazi2025corr2distrib} predicts a descriptor and a local frame per pixel, so that a single correspondence yields rotation hypotheses; the hypotheses of all pixels are grouped, solved with PnP-RANSAC, and scored into a set of poses with confidences. In these methods each pixel's distribution is predicted independently, and agreement between pixels is only established afterwards, by RANSAC or by grouping hypotheses. 6D-Diff~\cite{xu2024diff6d} denoises a set of sparse 2D keypoints jointly, but averages its samples into a single pose.

Instead of modeling uncertainty directly in pose space or across independent pixels, \method formulates ambiguity as a distribution over complete, dense correspondence maps: a learned flow transports noise into a spatially coherent coordinate map per sample, which \ac{PnP} resolves into a 6D pose, naturally yielding the full pose distribution through repeated sampling.
\section{Method}
\label{sec:method}

We present \method, a generative framework that samples from the distribution over 6D object poses that an image leaves open. Rather than parameterizing complex multi-modal density functions directly over the non-Euclidean Lie group $\SEthree$, \method models a continuous density over dense pixel-aligned 2D--3D correspondences, which are then mapped to 6D poses by a perspective solver without learned parameters.

\subsection{Problem Formulation}
\label{sec:method_form}

Let $\img \in \mathbb{R}^{H \times W \times 3}$ denote an RGB image crop containing an object with known camera intrinsics $\intr$. We define a \emph{correspondence state} $\state$ that densely maps crop pixels to 3D correspondences on the object surface and to object masks.

Instead of regressing a single pose \mbox{$\pose = (\rot, \trans) \in \SEthree$}, our objective is to learn the conditional distribution \mbox{$\dens(\state \mid \img)$}. A fixed geometric solver $\solver$ (\ac{PnP}) maps any sampled state to a pose hypothesis:
\begin{equation}
  \pose = \solver(\state), \qquad \text{where} \quad \state \sim \dens(\state \mid \img).
  \label{eq:pushforward}
\end{equation}
The induced pose distribution is the \emph{pushforward measure} of $\dens(\state \mid \img)$ under $\solver$. Sampling the 6D pose distribution thus reduces to drawing state hypotheses $\state$ and solving each independently (\cref{fig:method}).

\noindent This formulation offers three advantages:
\begin{enumerate}
  \item \textbf{Euclidean domain:} The state $\state$ is a fixed-size, pixel-aligned grid, so standard flow matching applies without a parameterization of $\SOthree$ or a flow defined on the rotation group itself.
  \item \textbf{Rigid poses by construction:} The solver $\solver$, which has no learned weights, turns every solved draw into a valid pose in $\SEthree$; the network never regresses rotation or translation.
  \item \textbf{No symmetry labels:} Where symmetry or a hidden feature lets several correspondence maps explain the crop equally well, a generative model of $\state$ places mass on each of them, so multi-modality is learned from the coordinate distribution alone, without symmetry annotations in training or in the read-out.
\end{enumerate}

\subsection{Generative Model}
\label{sec:method_gen}

\paragraph{State Representation.}
The state combines three spatial channels of 3D object surface coordinates $\coord$, normalized to $[-1,1]$, and two binary object masks in $\{-1,+1\}$ into \mbox{$\state = (\coord, \mask_{\text{amodal}}, \mask_{\text{vis}}) \in \mathbb{R}^{5\times128\times128}$}; background pixels in $\coord$ carry the constant coordinate $0$. The \emph{amodal mask} selects valid pixels for \ac{PnP}, while the \emph{visible mask} isolates unoccluded surfaces for depth refinement. Jointly sampling all channels yields self-consistent hypotheses across geometry, silhouette, and occlusion status.

\paragraph{Flow Matching with Clean-State Prediction.}
We model $\dens(\state \mid \img)$ with conditional flow matching~\cite{lipman2023flowmatching, liu2023rectifiedflow} on the linear path $\noisy{t} = t\,\state + (1-t)\,\noise$, where $t \in [0, 1]$ and $\noise \sim \gauss$. Following JiT~\cite{li2025jit}, our network directly predicts the clean target state $\statehat = \net(\noisy{t}, t, \img)$ rather than the velocity or the noise, giving it its name \method. The model is optimized with the velocity loss, which for clean-state prediction is a reweighted state error:
\begin{equation}
  \Lflow = \lossw(t) \, \big\lVert \statehat - \state \big\rVert^2, \quad \lossw(t) = \frac{1}{\max(1-t, 0.05)^2}.
\end{equation}
The loss is averaged separately over the coordinates on the amodal mask, the background coordinates, and each mask. JiT shows that predicting the clean state matters when each token carries a high-dimensional patch, as here ($5\times8\times8$ values): clean states lie on a low-dimensional manifold, while noise and velocity do not.

\paragraph{Coordinate-Code Loss.}
We supplement $\Lflow$ with a loss $\Lcode$ on the hierarchical continuous code of HccePose~\cite{wang2025hccepose}. HccePose predicts this code as additional output channels and decodes it into coordinates; we predict only the three coordinate channels and compute the code from them inside the loss. The code is an iterated tent map: with $\coord$ rescaled to $[0,1]$, $\code{0}=\coord$ and $\code{i}=\tent(\code{i-1})$, $\tent(c)=1-\lvert 1-2c\rvert$, for $8$ levels per axis. Level $i$ varies $2^i$ times faster than the coordinate, so comparing the codes of prediction and target adds weight to fine-scale errors. Generating the code as part of the state instead degrades performance. With $\Omega$ the object pixels and level weights $w_i\propto0.35^i$ normalized to mean $1$, the total loss is
\begin{equation}
  \begin{aligned}
    \mathcal{L} &= \Lflow + \mathbf{1}[s \ge s_0]\,\lossw(t)\,\Lcode, \\
    \Lcode &= \frac{1}{24\,\lvert\Omega\rvert}\sum_{p\in\Omega}\sum_{i=0}^{7} w_i\,\big\lVert \code{i}(\hat{\coord}_p) - \code{i}(\coord_p)\big\rVert^2,
  \end{aligned}
\end{equation}
where $\code{i}(\cdot)$ applies the code per axis and the code term is switched on after $s_0=5$k training steps $s$.

\paragraph{Architecture.}
The transformer denoiser cuts $\noisy{t}$ into $8\times8$ patches, a $16\times16$ token grid. The image enters through DINOv3~\cite{simeoni2025dinov3}, which reads the crop at twice the resolution so that its patch-$16$ tokens form the same grid. We take the patch tokens of its last (12th) block, project them to $512$ channels, and concatenate them with the noisy-state tokens. A linear layer fuses each concatenated pair ($1024\to512$), and six transformer blocks of width $512$ process the $256$ tokens, each block applying self-attention over all tokens with 2D rotary position embeddings followed by an MLP, conditioned on $t$ through adaptive layer norm. A linear layer and an unpatchify block map the tokens back to the clean state $\statehat$ at resolution $128\times128$ with $5$ channels (\cref{fig:method}\,a).

\subsection{Sampling}
\label{sec:method_readout}

At inference time, state trajectories are integrated from initial Gaussian noise $\noisy{0} \sim \gauss$ at $t=0$ to $t=1$ using a numerical ODE solver (Heun's second-order method~\cite{heun1900, karras2022edm}) over $6$ uniform steps. The implied velocity field is defined as $\vel(\noisy{t},t) = (\statehat(\noisy{t},t) - \noisy{t})/(1-t)$, where $\statehat$ is the network's clean-state prediction. The final integration step directly adopts the terminal prediction $\statehat$ (\cref{fig:method}\,b).

\subsection{6D Pose Distributions}
\label{sec:method_pose}

Each generated state sample defines a self-contained hypothesis. The pixels in $\coord$ within the amodal mask $\mask_{\text{amodal}}$ provide 2D--3D correspondences between the image crop and the predicted surface coordinates. A \ac{PnP} solver (SQPnP~\cite{terzakis2020sqpnp} within RANSAC~\cite{fischler1981ransac}) solves each state into a 6D pose candidate. 

Because individual draws start from independent initial noise, sampling multiple states produces the pose distribution of~\cref{eq:pushforward}. Under viewpoint-dependent ambiguity, hypotheses diverge across valid geometric modes (\cref{fig:method}\,c), whereas unambiguous observations collapse to a single consistent estimate (\cref{fig:teaser}).

\section{Experiments}
\label{sec:experiments}

We evaluate \method on single-pose accuracy and on pose distributions. We first describe training, datasets and metrics, then report results on BOP and BOP-Distrib, show qualitative examples of ambiguity in real images, and discuss our ablations, sampling steps and runtime.

\subsection{Experimental Setup}
\label{sec:exp_protocol}

\paragraph{Training.}
We train one model per object exclusively on BOP PBR synthetic images~\cite{hodan2020bop} for $100\text{k}$ steps with a batch size of $64$. Optimization is performed using AdamW with a base learning rate of $2 \times 10^{-3}$ ($0.03\times$ multiplier for the DINOv3 backbone), a $500$-step linear warmup, cosine learning rate decay, and image augmentations following HccePose~\cite{wang2025hccepose}. For PBR$+$real evaluations, we fine-tune the synthetic-trained models on real training images for $5\text{k}$ steps per object on the three datasets with real training images. Training takes approximately $13$ hours per object on a single NVIDIA GeForce RTX 3090 GPU.

\paragraph{Datasets.}
To evaluate general pose accuracy against prior work, we test on all seven BOP-core datasets~\cite{hodan2024bop} (LM-O, T-LESS, TUD-L, IC-BIN, ITODD, HB, YCB-V; $108$ objects in total) using standard BOP default detections (GDRNPPDet\_PBRReal) and BOP'19 test targets following the official model-based 6D localization benchmark. To evaluate pose distributions under visual uncertainty, we use BOP-Distrib~\cite{meden2026bopdistrib}, which re-annotates T-LESS test instances with image-specific ground-truth pose sets $\mathcal{G}$, yielding a unique pose when distinguishing features are visible and multiple valid poses when they are occluded. On BOP-Distrib, we evaluate across all $30$ T-LESS objects as well as the $12$-object subset designated as geometrically symmetric (objects $1$--$4$, $13$--$18$, $24$, $30$).

\paragraph{Metrics.}
On the standard BOP benchmark, we report Average Recall (AR), defined as the mean of the \acf{VSD}, \ac{MSSD}, and \ac{MSPD} recall metrics across a range of error thresholds~\cite{hodan2024bop}. Under standard BOP rules, MSSD and MSPD consider a prediction correct if it matches \emph{any} candidate in a global symmetry list precomputed from 3D model geometry, regardless of image-specific visibility.

Conversely, BOP-Distrib evaluates against per-image ground-truth pose sets $\mathcal{G}$, which isolate only the hypotheses consistent with observable image evidence. For a single pose, BOP-Distrib reports the mean of MSSD and MSPD recall evaluated against $\mathcal{G}$. For a distribution of estimated poses $\{\hat{\pose}_i\}$ with probabilities $\{p_i\}$, where single-pose methods enter as Dirac distributions with $p=1$, it measures \emph{Precision} as the probability mass of estimates within threshold $\theta$ of any ground-truth pose in $\mathcal{G}$:
\begin{equation}
  \text{Precision} = \sum_i p_i\,\mathbf{1}\!\left[\min_{G \in \mathcal{G}} e(\hat{\pose}_i, G) < \theta\right].
\end{equation}
We calculate the \emph{Recall} as the fraction of ground-truth poses covered by at least one estimate:
\begin{equation}
  \text{Recall} = \frac{1}{\lvert\mathcal{G}\rvert}\sum_{G \in \mathcal{G}} \mathbf{1}\!\left[\min_i e(\hat{\pose}_i, G) < \theta\right].
\end{equation}
For a discussion of the recall metric, see Supplement~\cref{sm:bopdistrib}.
Evaluating the pose error $e$ under \acf{MSD} and \acf{MPD} yields $\text{P}_{\text{MSD}}$, $\text{R}_{\text{MSD}}$, $\text{P}_{\text{MPD}}$, and $\text{R}_{\text{MPD}}$. Scores are averaged across thresholds $\theta \in \{0.05, 0.10, 0.15, 0.20\}$ object diameters for MSD and $\{5, 10, 15, 20\}$\,px for MPD.

\paragraph{Pose Prediction.}
Each generated state sample is lifted to a 6D pose candidate via \ac{PnP} using the pixels within its amodal mask $\mask_{\text{amodal}}$. To filter out globally inconsistent hypotheses, we apply a fast \emph{silhouette check}, discarding draws whose rendered mask fails an intersection-over-union threshold ($\text{IoU} \ge 0.85$) with $\mask_{\text{amodal}}$. Validated draws are then processed under one of three evaluation schemes:
\begin{itemize}[leftmargin=*, itemsep=2pt]
  \item \textbf{Single Pose} (\cref{tab:bop_main}, \cref{tab:bopdistrib_main} upper block, and \cref{tab:bopdistrib_pr_main} single-draw row): From $8$ draws per default detection, we select the hypothesis with the highest PnP inlier count, leveraging the fact that internally consistent rigid states accumulate more inliers than mixed modes.
  \item \textbf{Pose Distribution} (\cref{tab:bopdistrib_pr_main}): We generate $128$ draws per crop and cluster them greedily into modes within a maximum surface distance radius $\mergerad = 0.025$ object diameters. Each mode is represented by its medoid and weighted by its share of surviving draws. Reporting all weighted modes allows the inferred posterior to smoothly cover continuous pose manifolds under object symmetry or occlusion.
  \item \textbf{Highest-Probability Mode} (\cref{tab:bopdistrib_main} lower block): Following the protocol of the distribution baselines, we report only the highest-confidence mode on ground-truth bounding boxes. We use $128$ draws and modes as for the pose distribution above and return the medoid of the highest-weighted mode.
\end{itemize}

\subsection{Single-Pose Accuracy on BOP}
\label{sec:exp_bop}

\begin{table*}[t]
\centering\small
\caption{\textbf{6D localization performance (AR) on the seven BOP-core datasets.} 
All methods are evaluated on seen objects using standard default detections (GDRNPPDet\_PBRReal). Datasets lacking real training images (LM-O, IC-BIN, ITODD, HB) are evaluated purely on PBR-trained weights for all methods (shown repeated in \textcolor{gray}{gray} for PBR+real rows). Bold and underlined values denote the best and second-best results per input modality and training regime, respectively.}
\label{tab:bop_main}
\setlength{\tabcolsep}{3.0pt}
\begin{tabular}{lllrrrrrrrr}
\toprule
Method & Training & Refinement & LM-O & T-LESS & TUD-L & IC-BIN & ITODD & HB & YCB-V & Mean \\
\midrule
\multicolumn{11}{l}{\textbf{RGB input}} \\
PFA~\cite{hu2022pfa} (PBR) & PBR & PFA & $\underline{0.745}$ & $0.719$ & $0.732$ & $0.600$ & $0.353$ & $0.841$ & $0.648$ & $0.663$ \\
GDRNPP~\cite{liu2025gdrnpp} (PBR) & PBR & -- & $0.713$ & $0.796$ & $0.752$ & $\underline{0.623}$ & $0.448$ & $0.869$ & $0.713$ & $0.702$ \\
ZebraPose~\cite{su2022zebrapose} (PBR) & PBR & -- & $0.729$ & $\underline{0.811}$ & $\underline{0.756}$ & $0.592$ & $0.504$ & $\mathbf{0.921}$ & $\underline{0.729}$ & $\underline{0.720}$ \\
HccePose~\cite{wang2025hccepose} & PBR & -- & $\mathbf{0.755}$ & -- & -- & $\mathbf{0.635}$ & $\mathbf{0.542}$ & $\underline{0.919}$ & -- & -- \\
\oursrow Ours & PBR & -- & $0.722$ & $\mathbf{0.840}$ & $\mathbf{0.770}$ & $0.582$ & $\underline{0.516}$ & $0.898$ & $\mathbf{0.739}$ & $\mathbf{0.724}$ \\
\cmidrule(l{2pt}r{2pt}){1-11}
GDRNPP~\cite{liu2025gdrnpp} & PBR+real & -- & \textcolor{black!45}{$0.713$} & $0.786$ & $0.831$ & \textcolor{black!45}{$0.623$} & \textcolor{black!45}{$0.448$} & \textcolor{black!45}{$0.869$} & $0.825$ & $0.728$ \\
ZebraPose~\cite{su2022zebrapose} & PBR+real & -- & \textcolor{black!45}{$0.729$} & $0.821$ & $\underline{0.850}$ & \textcolor{black!45}{$0.592$} & \textcolor{black!45}{$0.504$} & \textcolor{black!45}{$0.922$} & $0.828$ & $\underline{0.749}$ \\
HccePose~\cite{wang2025hccepose} & PBR+real & -- & \textcolor{black!45}{$0.755$} & $\mathbf{0.856}$ & $\mathbf{0.869}$ & \textcolor{black!45}{$0.635$} & \textcolor{black!45}{$0.542$} & \textcolor{black!45}{$0.919$} & $\underline{0.839}$ & $\mathbf{0.774}$ \\
\oursrow Ours & PBR+real & -- & \textcolor{black!45}{$0.722$} & $\underline{0.828}$ & $0.807$ & \textcolor{black!45}{$0.582$} & \textcolor{black!45}{$0.516$} & \textcolor{black!45}{$0.898$} & $\mathbf{0.856}$ & $0.744$ \\
\midrule
\multicolumn{11}{l}{\textbf{RGB-D input (networks trained on RGB)}} \\
PFA~\cite{hu2022pfa} (PBR) & PBR & PFA & $\underline{0.797}$ & $0.802$ & $0.893$ & $0.676$ & $0.469$ & $0.869$ & $0.826$ & $0.762$ \\
PFA~\cite{hu2022pfa} & PBR & PFA & $0.792$ & -- & -- & $0.706$ & $0.526$ & $0.867$ & -- & -- \\
GDRNPP~\cite{liu2025gdrnpp} (PBR) & PBR & CIR-style & $0.775$ & $\underline{0.852}$ & $\underline{0.929}$ & $\underline{0.722}$ & $0.679$ & $0.926$ & $\underline{0.906}$ & $\underline{0.827}$ \\
GDRNPP~\cite{liu2025gdrnpp} (Fast) & PBR & depth adjust & $0.792$ & -- & -- & $0.702$ & $0.588$ & $0.909$ & -- & -- \\
ZebraPose~\cite{su2022zebrapose} & PBR & ICP & $0.752$ & -- & -- & $0.652$ & $0.527$ & $0.883$ & -- & -- \\
HccePose~\cite{wang2025hccepose} & PBR & FoundationPose & $\mathbf{0.805}$ & -- & -- & $\mathbf{0.724}$ & $\mathbf{0.734}$ & $\underline{0.931}$ & -- & -- \\
\oursrow Ours & PBR & ICP & $\underline{0.797}$ & $\mathbf{0.888}$ & $\mathbf{0.945}$ & $0.707$ & $\underline{0.710}$ & $\mathbf{0.942}$ & $\mathbf{0.923}$ & $\mathbf{0.845}$ \\
\cmidrule(l{2pt}r{2pt}){1-11}
PFA~\cite{hu2022pfa} & PBR+real & PFA & \textcolor{black!45}{$0.792$} & $0.849$ & $\underline{0.963}$ & \textcolor{black!45}{$0.706$} & \textcolor{black!45}{$0.526$} & \textcolor{black!45}{$0.867$} & $0.899$ & $0.800$ \\
GDRNPP~\cite{liu2025gdrnpp} & PBR+real & CIR-style & \textcolor{black!45}{$0.775$} & $0.874$ & $\mathbf{0.966}$ & \textcolor{black!45}{$0.722$} & \textcolor{black!45}{$0.679$} & \textcolor{black!45}{$0.926$} & $\underline{0.921}$ & $0.838$ \\
GDRNPP~\cite{liu2025gdrnpp} (Fast) & PBR+real & depth adjust & \textcolor{black!45}{$0.792$} & $0.872$ & $0.936$ & \textcolor{black!45}{$0.702$} & \textcolor{black!45}{$0.588$} & \textcolor{black!45}{$0.909$} & $0.834$ & $0.805$ \\
ZebraPose~\cite{su2022zebrapose} & PBR+real & ICP & \textcolor{black!45}{$0.752$} & $0.727$ & $0.948$ & \textcolor{black!45}{$0.652$} & \textcolor{black!45}{$0.527$} & \textcolor{black!45}{$0.883$} & $0.866$ & $0.765$ \\
HccePose~\cite{wang2025hccepose} & PBR+real & FoundationPose & \textcolor{black!45}{$0.805$} & $\underline{0.879}$ & $0.944$ & \textcolor{black!45}{$0.724$} & \textcolor{black!45}{$0.734$} & \textcolor{black!45}{$0.931$} & $0.911$ & $\underline{0.847}$ \\
\oursrow Ours & PBR+real & ICP & \textcolor{black!45}{$0.797$} & $\mathbf{0.897}$ & $0.962$ & \textcolor{black!45}{$0.707$} & \textcolor{black!45}{$0.710$} & \textcolor{black!45}{$0.942$} & $\mathbf{0.931}$ & $\mathbf{0.849}$ \\
\bottomrule
\end{tabular}
\end{table*}

\Cref{tab:bop_main} summarizes Average Recall (AR) performance across RGB and RGB-D modalities under both PBR-only and PBR$+$real training regimes.

\paragraph{RGB Input under PBR Synthetic Training.}
When operating strictly on RGB input with per-object networks trained solely on PBR synthetic renders, \method achieves a top-ranking mean AR of $0.724$ among PBR-only entries, outperforming ZebraPose ($0.720$), GDRNPP ($0.702$), and PFA ($0.663$). \method achieves the highest scores on T-LESS ($0.840$ vs.\ ZebraPose's $0.811$), TUD-L ($0.770$), and YCB-V ($0.739$). HccePose reports PBR-only results exclusively on the four datasets without real training data (LM-O, IC-BIN, ITODD, HB), and leads on LM-O, IC-BIN and ITODD; on HB, ZebraPose is marginally ahead ($0.921$ vs.\ $0.919$).

\paragraph{RGB Input with Real-Image Fine-Tuning.}
Fine-tuning our PBR-trained weights for $5\text{k}$ steps on dataset-specific real images substantially improves performance on YCB-V (increasing from $0.739$ to $0.856$, establishing the highest overall RGB score on this benchmark) and TUD-L (rising from $0.770$ to $0.807$). On T-LESS, fine-tuning introduces a subtle bias along the camera Z-axis ($0.5\text{--}1.3\%$ under-estimation of distance), resulting in a slight score change from $0.840$ to $0.828$; depth refinement removes this offset (RGB-D: $0.897$). Overall, our fine-tuned RGB model achieves a mean AR of $0.744$.

\paragraph{RGB-D Input via Learning-Free Depth Refinement.}
When depth data is available, we apply a two-stage, learning-free refinement to the selected 6D pose: (i) an unconstrained translation along the viewing ray to align the median depth discrepancy over the predicted visible mask $\mask_{\text{vis}}$ without altering 2D projection, followed by (ii) point-to-point ICP~\cite{besl1992icp}. This introduces no secondary learned networks beyond the visible mask predicted natively by \method. Under PBR-only training, this lightweight depth stage raises our mean AR to $0.845$, outperforming GDRNPP with its learned RGB-D refiner ($0.827$) and PFA ($0.762$). With real-image fine-tuning, our RGB-D mean reaches $0.849$, the highest mean among the compared methods, ahead of HccePose paired with FoundationPose~\cite{wen2024foundationpose} ($0.847$) and GDRNPP ($0.838$). Notably, our PBR-only RGB-D configuration leads all competing methods, including those trained on real images, on T-LESS ($0.888$), HB ($0.942$) and YCB-V ($0.923$).
\subsection{Per-Image Ground Truth: BOP-Distrib}
\label{sec:exp_bopdistrib}

BOP-Distrib evaluates predictions against T-LESS per-image ground-truth sets $\mathcal{G}$, which strictly retain hypotheses supported by observable surface features. \Cref{tab:bopdistrib_main} reports single-pose performance, while \cref{tab:bopdistrib_pr_main} evaluates full multi-modal posteriors against single-pose and distribution baselines.

\paragraph{Single-Pose Accuracy under Visual Ambiguity.}
\Cref{tab:bopdistrib_main} summarizes MSSD and MSPD recall for each method's primary pose estimate. Existing 6D pose estimators suffer from a clear dichotomy: single-pose networks achieve high accuracy under standard BOP rules but collapse under image-specific evaluation, whereas distribution methods yield broad multi-modal recall at the expense of single-pose precision. For instance, when evaluated against per-image ground truth (BOP-Distrib), strong single-pose baselines such as HccePose and ZebraPose drop precipitously ($0.894 \rightarrow 0.595$ and $0.849 \rightarrow 0.568$, respectively), as their canonicalized target formulations train them to ignore visual evidence that breaks symmetry. 

Conversely, \method bridges this gap within a single framework. Operating on default detections, \method achieves a mean recall of $0.804$ on BOP-Distrib---ranking first among all RGB methods---while dropping only $0.070$ from its standard BOP score. On ground-truth bounding boxes, our highest-probability mode reaches $0.826$, outperforming dedicated distribution baselines including Corr2Distrib ($0.719$), SpyroPose ($0.647$), and LiePose ($0.622$). By learning distributions over dense correspondences directly from image evidence without explicit symmetry supervision, \method delivers high-precision estimates for unambiguous views while naturally spanning valid modes under ambiguity.

\begin{table}[t]
\centering\footnotesize
\caption{\textbf{Comparison between BOP and BOP-Distrib performance.} T-LESS, RGB. Mean of MSSD and MSPD recall on BOP and BOP-Distrib. Bold/underlined: best/second. Upper block: one pose per instance, default detections. Lower block: highest-probability mode on ground-truth boxes (distribution methods' protocol). Baselines from~\cite{meden2026bopdistrib,meden2026bopdistribpp}; Corr2Distrib from~\cite{brazi2025corr2distrib}.}
\label{tab:bopdistrib_main}
\setlength{\tabcolsep}{4pt}
\begin{tabular}{lrcrc}
\toprule
& \multicolumn{2}{c}{BOP} & \multicolumn{2}{c}{BOP-Distrib} \\
\cmidrule(lr){2-3}\cmidrule(lr){4-5}
Method & Mean & Rank & Mean & Rank \\
\midrule
\multicolumn{5}{l}{\emph{one pose per instance, default detections}} \\
ZebraPose~\cite{su2022zebrapose} & $0.849$ & $5$ & $0.568$ & $7$ \\
HccePose~\cite{wang2025hccepose} & $\mathbf{0.894}$ & $1$ & $0.595$ & $6$ \\
CosyPose~\cite{labbe2020cosypose}, 8 views & $0.872$ & $3$ & $0.606$ & $5$ \\
MegaPose~\cite{labbe2022megapose}, multi-hyp. & $0.807$ & $7$ & $0.677$ & $4$ \\
GenFlow~\cite{moon2024genflow}, multi-hyp. & $0.853$ & $4$ & $0.764$ & $3$ \\
FuseOcclu & $0.848$ & $6$ & $\underline{0.769}$ & $2$ \\
\oursrow Ours, one draw (most inliers) & $\underline{0.874}$ & $2$ & $\mathbf{0.804}$ & $1$ \\
\midrule
\multicolumn{5}{l}{\emph{highest-probability mode, ground-truth boxes}} \\
LiePose~\cite{hsiao2024ambiguity} (GT mask) & $\underline{0.761}$ & $2$ & $0.622$ & $4$ \\
SpyroPose~\cite{haugaard2023spyropose} & $0.683$ & $3$ & $0.647$ & $3$ \\
Corr2Distrib~\cite{brazi2025corr2distrib} & -- & -- & $\underline{0.719}$ & $2$ \\
\oursrow Ours, highest-probability mode & $\mathbf{0.890}$ & $1$ & $\mathbf{0.826}$ & $1$ \\
\bottomrule
\end{tabular}
\end{table}

\paragraph{Distribution Precision and Recall.}
\Cref{tab:bopdistrib_pr_main} evaluates full posterior distributions, scoring single-pose baselines as Dirac distributions ($p=1$).{\renewcommand{\thefootnote}{$*$}\footnotetext{Recall as coverage of $\mathcal{G}$, the rule used for the published BOP-Distrib results (confirmed by the authors); Eq.~8 of the BOP-Distrib paper differs, see Supplement~\cref{sm:bopdistrib}.}} We additionally evaluate the released weights of HccePose and ZebraPose under this metric. Among single-pose entries, our single draw with the most inliers achieves the highest scores in all four metrics on the full dataset and in both recalls on the symmetric subset, where FuseOcclu has the higher precision ($0.524$/$0.861$ against $0.467$/$0.803$, MSD/MPD). Its precision ($0.828$ MPD) exceeds that of all distribution baselines, although it uses default detections, not ground-truth boxes. 

When evaluated as a full pose posterior, \method achieves the highest precision across all distribution methods ($0.808$ MPD vs.\ at most $0.684$ for prior work) while maintaining a competitive recall of $0.874$ MPD ($0.032$ below LiePose, which uses ground-truth masks and real training images). While prior distribution methods reach high recall at low precision, \method maintains a good balance of both.

\begin{table}[t]
  \centering
  \small
  \caption{\textbf{Precision-recall evaluation on T-LESS under per-image ground truth (BOP-Distrib~\cite{meden2026bopdistrib}).} MSD and MPD across all T-LESS objects and the symmetric object subset. Bold and underlined entries highlight the best and second-best results within each group. GT (ground-truth visible box; GT+m includes ground-truth visible mask), det (BOP default detections), own (method-specific detector). R$^{*}$: coverage recall (see footnote and Supplement~\cref{sm:bopdistrib}).}
  \label{tab:bopdistrib_pr_main}
  \setlength{\tabcolsep}{3pt}
  \resizebox{\linewidth}{!}{%
  \begin{tabular}{lllrrrrrrrr}
    \toprule
    & & & \multicolumn{4}{c}{all $30$ objects} & \multicolumn{4}{c}{symmetric objects} \\
    \cmidrule(lr){4-7}\cmidrule(lr){8-11}
    Method & Train & Crop & P$_\text{MSD}$ & R$^{*}_\text{MSD}$ & P$_\text{MPD}$ & R$^{*}_\text{MPD}$ & P$_\text{MSD}$ & R$^{*}_\text{MSD}$ & P$_\text{MPD}$ & R$^{*}_\text{MPD}$ \\
    \midrule
    \multicolumn{11}{l}{\emph{Distribution}} \\
    SpyroPose~\cite{haugaard2023spyropose} & PBR & GT & $\underline{0.328}$ & $0.481$ & $0.559$ & $0.555$ & $\underline{0.315}$ & $0.427$ & $\underline{0.705}$ & $0.608$ \\
    LiePose~\cite{hsiao2024ambiguity} & PBR & GT+m & $0.246$ & $0.714$ & $0.612$ & $\underline{0.895}$ & $0.183$ & $\underline{0.616}$ & $0.636$ & $\underline{0.873}$ \\
    LiePose~\cite{hsiao2024ambiguity} & PBR+real & GT+m & $0.299$ & $\mathbf{0.754}$ & $\underline{0.684}$ & $\mathbf{0.906}$ & $0.241$ & $\mathbf{0.670}$ & $0.703$ & $\mathbf{0.881}$ \\
    Corr2Distrib~\cite{brazi2025corr2distrib} & PBR & GT & $0.260$ & $\underline{0.720}$ & $0.623$ & $0.892$ & -- & -- & -- & -- \\
    \oursrow Ours, modes & PBR & GT & $\mathbf{0.534}$ & $0.701$ & $\mathbf{0.808}$ & $0.874$ & $\mathbf{0.422}$ & $0.571$ & $\mathbf{0.780}$ & $0.797$ \\
    \midrule
    \multicolumn{11}{l}{\emph{Single pose}} \\
    FuseOcclu & PBR+real & own & $\underline{0.554}$ & $\underline{0.357}$ & $\underline{0.809}$ & $\underline{0.542}$ & $\mathbf{0.524}$ & $\underline{0.257}$ & $\mathbf{0.861}$ & $\underline{0.453}$ \\
    CosyPose~\cite{labbe2020cosypose}, 8 views & PBR+real & own & $0.435$ & $0.257$ & $0.531$ & $0.309$ & $0.291$ & $0.065$ & $0.400$ & $0.105$ \\
    GenFlow~\cite{moon2024genflow}, multi-hyp. & PBR+real & det & $0.524$ & $0.349$ & $0.777$ & $0.522$ & $0.458$ & $0.208$ & $0.765$ & $0.378$ \\
    HccePose~\cite{wang2025hccepose} & PBR+real & det & $0.346$ & $0.225$ & $0.506$ & $0.315$ & $0.201$ & $0.084$ & $0.379$ & $0.154$ \\
    ZebraPose~\cite{su2022zebrapose} & PBR & det & $0.301$ & $0.201$ & $0.484$ & $0.301$ & $0.154$ & $0.067$ & $0.361$ & $0.147$ \\
    \oursrow Ours, one draw (most inliers) & PBR & det & $\mathbf{0.577}$ & $\mathbf{0.413}$ & $\mathbf{0.828}$ & $\mathbf{0.583}$ & $\underline{0.467}$ & $\mathbf{0.276}$ & $\underline{0.803}$ & $\mathbf{0.481}$ \\
    \bottomrule
  \end{tabular}}
\end{table}

\subsection{Ambiguity in Real Images}
\label{sec:exp_mug}

\begin{figure}[t]
\centering
\includegraphics[width=0.94\linewidth]{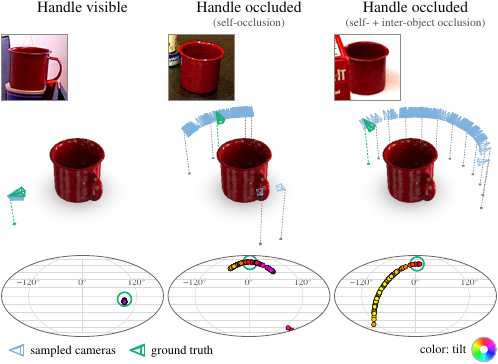}
\caption{\textbf{Learned pose distributions for the YCB-V mug.} Qualitative examples on real images under varying handle visibility (visible, self-occluded, and further occluded by clutter), from $128$ RGB-only draws per crop. In the self-occluded case, $2$ draws falsely place the handle toward the camera. \textit{Top:} Input crop and 3D visualization of the mug with ground-truth and predicted camera poses. \textit{Bottom:} Sampled camera poses relative to the BOP ground truth on a Mollweide projection of $\SOthree$ (position: direction of one rotation axis; color: rotation about it).}
\label{fig:mug}
\end{figure}

\Cref{fig:mug} illustrates predicted distributions for the YCB-V mug, an object whose rotational ambiguity depends entirely on handle visibility. When the handle is fully visible, sampled poses concentrate into a single mode. When the handle is self-occluded or hidden behind external clutter, the sampled hypotheses expand across the continuous arc of valid poses that keep the handle out of view, with the spread widening under additional inter-object occlusion. In two sampled draws, the handle is erroneously predicted facing toward the camera, illustrating a rare failure mode of our correspondence sampling. 
Crucially, this adaptive multi-modality is learned entirely from synthetic training data without ambiguity supervision.

\subsection{Ablations}
\label{sec:exp_ablation}

\begin{table}[t]
\centering\footnotesize
\caption{\textbf{Ablations on IC-BIN.} Single-pose BOP AR ($8$ draws, most inliers) with one component changed at a time;
$\Delta$ against the full recipe.}
\label{tab:icbin_ablation}
\setlength{\tabcolsep}{2.5pt}
\begin{tabular}{llrr}
\toprule
Group & Arm & AR & $\Delta$ \\
\midrule
\multicolumn{4}{l}{\emph{RGB ablations}} \\
Recipe & full recipe & $0.580$ & --- \\
Backbone & DINOv2 & $0.560$ & $-0.020$ \\
 & DINOv1 & $0.534$ & $-0.046$ \\
 & DINOv3 frozen & $0.426$ & $-0.154$ \\
 & none (raw RGB patches) & $0.288$ & $-0.292$ \\
Resolution & output at $256$\,px, patch $16$ & $0.570$ & $-0.010$ \\
 & DINOv3 at $128$\,px & $0.561$ & $-0.019$ \\
Loss & no coordinate-code loss & $0.565$ & $-0.015$ \\
 & no background supervision & $0.556$ & $-0.024$ \\
 & $v$- instead of $x$-prediction & $0.153$ & $-0.427$ \\
Inference & no silhouette check & $0.580$ & $+0.000$ \\
\midrule
\multicolumn{4}{l}{\emph{RGB-D ablations}} \\
Depth & none (RGB only) & $0.580$ & --- \\
 & ray shift, amodal mask & $0.609$ & $+0.029$ \\
 & ray shift, GT visib. (oracle) & $0.663$ & $+0.083$ \\
 & ray shift, visible mask & $0.675$ & $+0.095$ \\
 & ray shift, visible, $+$ICP & $0.704$ & $+0.124$ \\
\bottomrule
\end{tabular}
\end{table}

\Cref{tab:icbin_ablation} presents component ablations on IC-BIN alongside depth refinement gains evaluated under single-pose AR.

\paragraph{Backbone and Resolution.}
Pretrained vision features are critical to performance: removing the backbone (raw RGB patches) or freezing the DINOv3 weights causes a sharp drop in accuracy, whereas earlier DINO variants exhibit smaller degradations. Downsampling the input crop resolution for DINOv3 negatively impacts AR, whereas generating the state at a higher resolution yields no further gain.

\paragraph{Formulation and Losses.}
Predicting velocity rather than the clean state leads to training collapse, aligning with findings in JiT~\cite{li2025jit} for high-dimensional patch outputs (\cref{sec:method_gen}). Additionally, both the coordinate-code loss and background coordinate supervision provide moderate performance contributions. The silhouette check leaves single-pose AR unchanged but we found it to slightly ($0.002$--$0.007$) improve the distribution recall.

\paragraph{Depth Refinement.}
For RGB-D input, translating the pose along the camera viewing ray to match the median sensor depth over the predicted visible mask $\mask_{\text{vis}}$ yields the largest accuracy increase while preserving 2D projection alignment. Using the amodal mask instead produces a substantially smaller gain due to depth contamination from foreground occluders; the predicted visible mask slightly outperforms the annotated ground-truth mask. Subsequent ICP refinement provides an incremental boost, reaching a cumulative gain of $+0.124$ AR over the RGB baseline.

\subsection{Sampling Steps, Runtime and Limitations}
\label{sec:exp_sampling}

\begin{table}[t]
\centering\footnotesize
\caption{\textbf{Number of Heun steps.} IC-BIN AR of the full recipe against the number of Heun steps ($8$ draws, most-inlier selection).}
\label{tab:steps}
\setlength{\tabcolsep}{2.2pt}
\begin{tabular}{@{}lccccccccc@{}}
\toprule
Steps & 1 & 2 & 3 & 4 & 6 & 8 & 12 & 16 & 32 \\
\midrule
AR & 0.567 & 0.579 & 0.581 & 0.582 & 0.580 & 0.577 & 0.568 & 0.570 & 0.536 \\
\bottomrule
\end{tabular}
\end{table}

\begin{figure}[t]
\centering
\includegraphics[width=\linewidth]{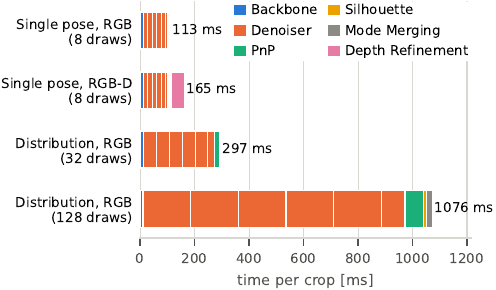}\vspace{-3pt}
\caption{\textbf{Inference time per crop} by pipeline stage (RTX 3090, $6$ Heun steps); the denoiser bar (orange) is split into its Heun steps.}
\label{fig:pipeline_speed}
\end{figure}

\Cref{fig:pipeline_speed} breaks down the per-crop runtime of our pipeline. The denoiser dominates execution time across all configurations: its computational cost scales linearly with both the number of sampled draws and the number of network evaluations per draw, whereas the vision backbone, \ac{PnP} solver, silhouette check, and mode merging collectively account for only a small fraction of the total overhead. While our default configuration uses $6$ Heun steps ($11$ network evaluations) to operate reliably near the accuracy plateau, single-pose ablations on IC-BIN (\cref{tab:steps}) demonstrate that sampling can be accelerated down to lower step counts with minimal loss in performance, offering a flexible speed--accuracy trade-off for latency-critical applications.

\paragraph{Limitations.}
In rare cases, sampling produces outlier draws. While the silhouette check removes these outliers if the rendered mask contradicts the predicted one, it retains pose hypotheses that remain consistent with the silhouette, which require depth or stronger image evidence to resolve.
\section{Conclusion}
\label{sec:conclusion}

We have presented \method, a transformer-based generative network for model-based 6D object pose estimation. 
By formulating pose distributions via flow matching over dense 2D--3D correspondence maps resolved via \ac{PnP}, our approach naturally captures complex viewpoint-dependent ambiguities without explicit symmetry supervision during training, demonstrating that multi-modal pose distributions can effectively be modeled over holistic correspondence fields rather than directly in $\SEthree$ or across independent pixels.
A single model supports both single-pose estimation and multi-modal distribution sampling, achieving state-of-the-art precision among distribution baselines on BOP-Distrib at competitive recall while simultaneously setting the best mean AR among PBR-trained RGB methods across the seven BOP-core datasets, effectively bridging the gap between deterministic and distribution-based pose estimators.
By generating spatially coherent correspondence hypotheses over all pixels jointly, \method paves the way for pose estimation that captures visual ambiguity while retaining high single-pose accuracy.

\section*{LLM Usage Statement}
We used Claude (Anthropic) through the Claude Code agent as a coding and writing assistant. It
wrote and debugged parts of the training, evaluation and plotting code and of the experiment
scripts. The authors checked all code changes and results, verified
every reported number against the experiment outputs and every reference against its source, and
take full responsibility for the content of this paper.

{
    \small
    \bibliographystyle{ieeenat_fullname}
    \bibliography{main}
}

\clearpage
\maketitlesupplementary
\appendix
\setcounter{figure}{0}
\setcounter{table}{0}
\renewcommand{\thefigure}{S\arabic{figure}}
\renewcommand{\thetable}{S\arabic{table}}
\renewcommand{\theHfigure}{S\arabic{figure}}
\renewcommand{\theHtable}{S\arabic{table}}
\makeatletter
\renewenvironment{figure}[1][]{\@float{figure}[!htbp]}{\end@float}
\renewenvironment{table}[1][]{\@float{table}[!htbp]}{\end@float}
\makeatother
\renewcommand{\topfraction}{0.9}
\renewcommand{\bottomfraction}{0.8}
\renewcommand{\textfraction}{0.07}
\renewcommand{\floatpagefraction}{0.85}
\renewcommand{\dbltopfraction}{0.9}
\renewcommand{\dblfloatpagefraction}{0.85}
\setcounter{topnumber}{3}
\setcounter{bottomnumber}{2}
\setcounter{totalnumber}{5}
\setcounter{dbltopnumber}{3}
\raggedbottom
\section{Related methods at a glance}
\label{sm:related}

\Cref{tab:method_props} summarizes the methods we compare against (\cref{sec:related}).

\begin{table}[t]
\centering\footnotesize
\caption{\textbf{Taxonomy of related 6D pose estimators.} \emph{Symmetry Annot. in Training} indicates whether symmetry lists shape training targets by canonicalizing symmetric ground-truth poses or minimizing group losses.}
\label{tab:method_props}
\setlength{\tabcolsep}{3pt}
\begin{tabular}{llcc}
\toprule
Method & Output Type & Symmetry Annot. & Generative Model \\
       &             & in Training     & \\
\midrule
HccePose~\cite{wang2025hccepose}          & Single Pose  & \cmark & \xmark \\
ZebraPose~\cite{su2022zebrapose}          & Single Pose  & \cmark & \xmark \\
CosyPose~\cite{labbe2020cosypose}         & Single Pose  & \cmark & \xmark \\
GDRNPP~\cite{liu2025gdrnpp}               & Single Pose  & \cmark & \xmark \\
SurfEmb~\cite{haugaard2022surfemb}        & Single Pose & \xmark & \xmark \\
SpyroPose~\cite{haugaard2023spyropose}    & Distribution & \xmark & \xmark \\
Corr2Distrib~\cite{brazi2025corr2distrib} & Distribution & \xmark & \xmark \\
LiePose~\cite{hsiao2024ambiguity}         & Distribution & \xmark & \cmark\ (Diffusion) \\
\midrule
\method (ours)                            & Distribution & \xmark & \cmark\ (Flow Matching) \\
\bottomrule
\end{tabular}
\end{table}

\section{Model card}
\label{sm:model_card}

\Cref{tab:sm_model_card} lists every setting needed to rebuild the model. All $108$ BOP-core
objects use the same recipe; only the CAD model and the training images change.

\begin{table*}[p]
\centering\small
\caption{\textbf{\method's Model card.} Identical for all $108$ objects.}
\label{tab:sm_model_card}
\setlength{\tabcolsep}{5pt}
\renewcommand{\arraystretch}{1.08}
\begin{tabular}{@{}p{0.2\linewidth}p{0.76\linewidth}@{}}
\toprule
\multicolumn{2}{@{}l}{\textbf{State}} \\
Channels & $5\times128\times128$: object coordinates $(x,y,z)$ in the normalized model frame
  $(X-c)/s$ ($c$ the bounding-box center, $s$ the largest vertex distance from $c$), amodal
  mask, visible mask, both masks in $\{-1,+1\}$; background coordinates $0$ \\
\midrule
\multicolumn{2}{@{}l}{\textbf{Denoiser} (JiT-S/8~\cite{li2025jit}), $30.6$M parameters} \\
Patch embedding & patch $8$ ($16\times16$ tokens); conv $5{\to}256$ ($8\times8$, stride $8$), then
  $1\times1$ conv $256{\to}512$ \\
Blocks & $6$ blocks, width $512$, $8$ heads of $64$; pre-norm RMSNorm; QK-RMSNorm; SwiGLU MLP
  (hidden $1365$); no dropout \\
Position & 2D axial RoPE on queries and keys ($32$ dimensions per axis, $\theta=10^4$,
  coordinates $(i+\frac12)/16\cdot2\pi$); no additive embedding, no register tokens \\
Time & sinusoidal ($256$) $\to$ MLP $512$ $\to$ adaLN-Zero (shift, scale, gate for
  attention and MLP) in every block \\
Image condition & DINOv3 patch tokens: $1\times1$ conv $768{\to}512$, concatenated with the
  state token, linear $1024{\to}512$ before block $1$ (initialized to pass the state through) \\
Output & RMSNorm, adaLN, linear $512{\to}8\cdot8\cdot5$ (zero-initialized), unpatchified to
  $5\times128\times128$ \\
\midrule
\multicolumn{2}{@{}l}{\textbf{Image backbone} (DINOv3 ViT-B/16~\cite{simeoni2025dinov3}, LVD-1689M), $85.7$M parameters} \\
Input & the crop at $256\times256$, ImageNet normalization; $16\times16$ patch tokens \\
Features & output of block $12$ (before the final LayerNorm), registers and class token dropped \\
Training & fine-tuned at $0.03\times$ the denoiser's learning rate \\
\midrule
\multicolumn{2}{@{}l}{\textbf{Objective}} \\
Path & $\noisy{t}=t\,\state+(1-t)\,\noise$; network predicts $\statehat$;
  $t=\mathrm{sigmoid}(n)$, $n\sim\mathcal N(-0.8, 0.8^2)$ \\
Loss & weight $1/\max(1-t,0.05)^2$ per sample on every term: coordinate MSE over the amodal
  object pixels $+$ coordinate MSE over background pixels (target $0$) $+$ amodal-mask MSE
  $+$ visible-mask MSE (whole crop) $+$ coordinate-code MSE (HccePose code, $8$ levels per
  axis, level weight $0.35^i$ normalized to mean $1$, object pixels, from step $5$k) \\
Guidance & none (no condition dropout) \\
\midrule
\multicolumn{2}{@{}l}{\textbf{Training} (per object)} \\
Data & BOP \texttt{train\_pbr} instances of the object with visible fraction $\ge0.1$,
  $2048$ held out \\
Crops & stored at $2.5\times$ the box (visible or amodal box, $50/50$); training crop
  $1.5\times$ the box, scaled by $\mathcal U(0.75,1.25)$, center shifted by
  $\mathcal U(\pm0.25)$ of the box size \\
Augmentation & HccePose's~\cite{wang2025hccepose} (with $p=0.8$): salt-and-pepper, motion
  blur, coarse dropout (also removed from the visible-mask target), Gaussian blur, add,
  invert, multiply, contrast; no background replacement, no synthetic occluders \\
Optimizer & AdamW, $\beta=(0.9,0.95)$, weight decay $0.01$; learning rate $2\cdot10^{-3}$
  (backbone $6\cdot10^{-5}$), $500$ warm-up steps, cosine to $0$; no gradient clipping;
  bf16 autocast \\
Schedule & $100$k steps, batch $64$; final weights (no EMA) \\
Real fine-tune & T-LESS, TUD-L, YCB-V only (PBR+real rows): from the PBR weights, $5$k steps
  on the real training images (at most $10$k crops; T-LESS obj.~27: $1{,}167$), learning
  rate $2\cdot10^{-4}$, $250$ warm-up steps, code loss from step $0$, otherwise as above \\
Cost & $12.8$\,h for $100$k steps on one NVIDIA GeForce RTX 3090; $5$k fine-tune steps $\approx16$\,min \\
\midrule
\multicolumn{2}{@{}l}{\textbf{Inference}} \\
Crop & square, $1.25\times$ the detection box, no jitter; $128$\,px for the state, $256$\,px
  for DINOv3 \\
Sampling & $8$ draws ($128$ for distributions), $6$ Heun steps on $t\in\{0,\frac16,\dots,1\}$
  ($11$ network evaluations; the last step returns $\statehat$ directly), bf16 \\
Pose & pixels with amodal mask $>0.7$ (at least $20$); SQPnP in RANSAC, $2$\,px threshold in
  the $128$\,px crop, $200$ iterations, confidence $0.999$ \\
Filter, selection & keep draws whose rendered silhouette has IoU $\ge0.85$ with the draw's
  amodal mask (all if none); single pose: most PnP inliers; score: detection score \\
Distribution & greedy modes, radius $0.025$ diameters (maximum surface distance), medoid,
  weight $=$ share of kept draws \\
Depth & ray shift twice: median sensor$-$rendered depth over rendered pixels with visible
  mask $>0.7$ and valid depth (at least $50$); ICP: point-to-point, $4000$ area-uniform
  surface points, up to $2000$ depth points, $20$ iterations, pairs within
  $\min(80\text{th percentile}, 0.1\,\text{diam})$; rejected below $30\%$ matched or beyond
  $30^\circ$ or $0.3$ diameters; T-LESS depth re-registered (\cref{sm:depth}) \\
\bottomrule
\end{tabular}
\end{table*}

\paragraph{Training and test crops.} Training crops are framed at $1.5\times$ a ground
truth box with random scale and shift, test crops at $1.25\times$ the detection box. The
random framing covers the test framing. DINOv3 reads the training crop resampled to
$256$\,px from the stored crop.

\paragraph{Parameters.} The checkpoint holds $116.8$M parameters: $85.7$M in DINOv3 and
$30.6$M used by the denoiser.

\section{Depth refinement}
\label{sm:depth}

With RGB-D input, the selected pose is refined in two learning-free stages; the settings are
listed in \Cref{tab:sm_model_card}. First, the object is rendered at the pose, and the median
difference between the sensor depth and the rendered depth is taken over rendered pixels whose
predicted visible mask exceeds $0.7$ and whose sensor depth is valid (at least $50$ pixels).
The object is moved along its viewing ray by this offset, which leaves its 2D projection
unchanged; this step is applied twice. Second, the sensor depth inside the predicted visible
mask is back-projected (up to $2000$ points) and registered to $4000$ points sampled uniformly
by area on the mesh surface with point-to-point ICP ($20$ iterations, pairs within the smaller
of their $80$th distance percentile and $0.1$ diameters). The ICP result is kept only if at
least $30\%$ of the pairs are matched and it stays within $30^\circ$ and $0.3$ diameters of the
ray-shifted pose; otherwise the ray-shifted pose is used. Because both stages compare the
model with the sensor depth pixel by pixel, they assume that depth and RGB are registered.
On T-LESS, the Primesense depth is offset from the RGB image by about $2$\,px vertically; we
estimate this offset on the real training images and shift the test depth by it.

\section{BOP-Distrib: Recall Definitions and Justification for Coverage}
\label{sm:bopdistrib}

\begin{table*}[t]
  \centering
  \small
  \caption{\textbf{All BOP-Distrib variants.} Precision (P) and recall (R) on T-LESS (BOP-Distrib~\cite{meden2026bopdistrib}), every draw count, merge radius and recall rule we scored for our method, beside the rows of \cref{tab:bopdistrib_pr_main} of the main paper. Bold/underlined: best/second per column within a group, over all rows except those with weighted recall. Recall: \emph{weighted} (our method only, for comparison), BOP-Distrib Eq.~8, which credits each ground-truth pose with $\min(p, 1/|G|)$ of its closest estimate; \emph{coverage}, which credits $1/|G|$ to every ground-truth pose with an estimate within the threshold, the rule of the published BOP-Distrib results (\cref{sm:bopdistrib}). Precision is the same under both, and so is recall for a single pose; `--': single pose, or not stated by the source. $K$: draws per crop; $\tau/d$: radius, as a fraction of the object diameter, at which draws are merged into modes. Crop: GT, the ground-truth visible box (GT$+$m: and the visible mask); det, the BOP default detections; own, the method's own detector. $^\dagger$As published in BOP-Distrib, Tab.~3; $^\ddagger$Corr2Distrib, Tab.~I, no symmetric subset reported. All other rows scored by us with the released toolkit (HccePose and ZebraPose from their released weights). Symmetric objects: $1$--$4$, $13$--$18$, $24$, $30$.}
  \label{tab:sm_bopdistrib_pr}
  \setlength{\tabcolsep}{3pt}
  \resizebox{\linewidth}{!}{%
  \begin{tabular}{llllrlrrrrrrrr}
    \toprule
    & & & & & & \multicolumn{4}{c}{all $30$ objects} & \multicolumn{4}{c}{symmetric objects} \\
    \cmidrule(lr){7-10}\cmidrule(lr){11-14}
    Method & Train & Crop & Recall & $K$ & $\tau/d$ & P$_\text{MSD}$ & R$_\text{MSD}$ & P$_\text{MPD}$ & R$_\text{MPD}$ & P$_\text{MSD}$ & R$_\text{MSD}$ & P$_\text{MPD}$ & R$_\text{MPD}$ \\
    \midrule
    \multicolumn{14}{l}{\emph{Distribution}} \\
    SpyroPose~\cite{haugaard2023spyropose}$^\dagger$ & PBR & GT & coverage & -- & -- & $0.328$ & $0.481$ & $0.559$ & $0.555$ & $0.315$ & $0.427$ & $0.705$ & $0.608$ \\
    LiePose~\cite{hsiao2024ambiguity}$^\dagger$ & PBR & GT+m & coverage & -- & -- & $0.246$ & $0.714$ & $0.612$ & $\underline{0.895}$ & $0.183$ & $\underline{0.616}$ & $0.636$ & $\underline{0.873}$ \\
    LiePose~\cite{hsiao2024ambiguity}$^\dagger$ & PBR+real & GT+m & coverage & -- & -- & $0.299$ & $\mathbf{0.754}$ & $0.684$ & $\mathbf{0.906}$ & $0.241$ & $\mathbf{0.670}$ & $0.703$ & $\mathbf{0.881}$ \\
    Corr2Distrib~\cite{brazi2025corr2distrib}$^\ddagger$ & PBR & GT & -- & -- & -- & $0.260$ & $\underline{0.720}$ & $0.623$ & $0.892$ & -- & -- & -- & -- \\
    HccePose~\cite{wang2025hccepose}, 32 hyp. & PBR+real & det & coverage & 32 & 0.1 & $0.356$ & $0.237$ & $0.508$ & $0.318$ & $0.199$ & $0.086$ & $0.380$ & $0.155$ \\
    ZebraPose~\cite{su2022zebrapose}, 32 hyp. & PBR & det & coverage & 32 & 0.1 & $0.291$ & $0.205$ & $0.469$ & $0.305$ & $0.146$ & $0.067$ & $0.348$ & $0.150$ \\
    \oursrow Ours, modes & PBR & det & weighted & 32 & 0.1 & $0.528$ & $0.496$ & $0.787$ & $0.707$ & $0.413$ & $0.373$ & $0.748$ & $0.643$ \\
    \oursrow Ours, modes & PBR & det & coverage & 32 & 0.1 & $0.528$ & $0.574$ & $0.787$ & $0.813$ & $0.413$ & $0.415$ & $0.748$ & $0.707$ \\
    \oursrow Ours, modes & PBR & GT & weighted & 32 & 0.1 & $0.532$ & $0.499$ & $0.806$ & $0.729$ & $0.417$ & $0.378$ & $0.777$ & $0.675$ \\
    \oursrow Ours, modes & PBR & GT & coverage & 32 & 0.1 & $0.532$ & $0.580$ & $0.806$ & $0.836$ & $0.417$ & $0.420$ & $0.777$ & $0.738$ \\
    \oursrow Ours, modes & PBR & GT & weighted & 128 & 0.1 & $0.538$ & $0.502$ & $0.809$ & $0.711$ & $0.424$ & $0.388$ & $0.781$ & $0.654$ \\
    \oursrow Ours, modes & PBR & GT & coverage & 128 & 0.1 & $\mathbf{0.538}$ & $0.611$ & $\mathbf{0.809}$ & $0.863$ & $\mathbf{0.424}$ & $0.464$ & $\mathbf{0.781}$ & $0.781$ \\
    \oursrow Ours, modes & PBR & GT & weighted & 128 & 0.025 & $0.534$ & $0.312$ & $0.808$ & $0.413$ & $0.422$ & $0.291$ & $0.780$ & $0.420$ \\
    \oursrow Ours, modes & PBR & GT & coverage & 128 & 0.025 & $\underline{0.534}$ & $0.701$ & $\underline{0.808}$ & $0.874$ & $\underline{0.422}$ & $0.571$ & $\underline{0.780}$ & $0.797$ \\
    \midrule
    \multicolumn{14}{l}{\emph{Single pose}} \\
    FuseOcclu$^\dagger$ & PBR+real & own & -- & -- & -- & $0.554$ & $0.357$ & $0.809$ & $0.542$ & $\mathbf{0.524}$ & $0.257$ & $\mathbf{0.861}$ & $0.453$ \\
    CosyPose~\cite{labbe2020cosypose}, 8 views$^\dagger$ & PBR+real & own & -- & -- & -- & $0.435$ & $0.257$ & $0.531$ & $0.309$ & $0.291$ & $0.065$ & $0.400$ & $0.105$ \\
    GenFlow~\cite{moon2024genflow}, multi-hyp.$^\dagger$ & PBR+real & det & -- & -- & -- & $0.524$ & $0.349$ & $0.777$ & $0.522$ & $0.458$ & $0.208$ & $0.765$ & $0.378$ \\
    HccePose~\cite{wang2025hccepose} & PBR+real & det & -- & -- & -- & $0.346$ & $0.225$ & $0.506$ & $0.315$ & $0.201$ & $0.084$ & $0.379$ & $0.154$ \\
    ZebraPose~\cite{su2022zebrapose} & PBR & det & -- & -- & -- & $0.301$ & $0.201$ & $0.484$ & $0.301$ & $0.154$ & $0.067$ & $0.361$ & $0.147$ \\
    \oursrow Ours, one draw (most inliers) & PBR & det & -- & 8 & -- & $\underline{0.577}$ & $\underline{0.413}$ & $\underline{0.828}$ & $\underline{0.583}$ & $\underline{0.467}$ & $\mathbf{0.276}$ & $\underline{0.803}$ & $\mathbf{0.481}$ \\
    \oursrow Ours, one draw (most inliers) & PBR & det & -- & 32 & -- & $\mathbf{0.580}$ & $\mathbf{0.415}$ & $\mathbf{0.830}$ & $\mathbf{0.585}$ & $0.461$ & $\underline{0.269}$ & $0.801$ & $\underline{0.480}$ \\
    \bottomrule
  \end{tabular}}
\end{table*}

\Cref{tab:bopdistrib_pr_main} of the main paper reports BOP-Distrib recall as \emph{coverage} ($R_\text{cov}$): the fraction of ground-truth poses that have at least one estimate within the error threshold. 
However, the official BOP-Distrib formulation defines recall using probability-weighted matching ($R_\text{w}$), which penalizes multi-modal predictions. 
While the BOP-Distrib paper defines $R_\text{w}$, \textbf{the authors confirmed via personal communication that the reported numbers were computed using $R_\text{cov}$}. Furthermore, they acknowledged the issues we identified in the original $R_\text{w}$ formulation and stated that an updated recall definition will be included in a forthcoming revision of their paper. 
This section discusses the original definitions, identifies critical flaws in the original $R_\text{w}$ formulation, and justifies our adoption of $R_\text{cov}$.

\paragraph{Two Recall Rules.}
Let $\mathcal{G}$ be the set of ground-truth poses, $\{(\hat{\pose}_i, p_i)\}_{i=1}^N$ the estimated poses with probabilities ($\sum p_i = 1$), $e$ a pose error metric, and $\theta$ a threshold. 
Let $i(G) = \arg\min_i e(\hat{\pose}_i, G)$ denote the estimate nearest to ground truth $G \in \mathcal{G}$. The two recall formulations are defined as:
\begin{align*}
  R_\text{cov} &= \frac{1}{\lvert\mathcal{G}\rvert} \sum_{G\in\mathcal{G}} 
    \mathbf{1}\big[e(\hat{\pose}_{i(G)}, G) < \theta\big], \\
  R_\text{w} &= \sum_{G\in\mathcal{G}} \min\!\Big(p_{i(G)}, \frac{1}{\lvert\mathcal{G}\rvert}\Big)\,
    \mathbf{1}\big[e(\hat{\pose}_{i(G)}, G) < \theta\big].
\end{align*}
While $R_\text{cov}$ evaluates pure spatial coverage by giving each ground-truth pose an equal share ($1/\lvert\mathcal{G}\rvert$), $R_\text{w}$ caps this share at the probability mass $p_{i(G)}$. 
Consequently, under $R_\text{w}$, a distribution spread across multiple valid modes receives diminished credit per mode, even when every mode correctly recovers a ground-truth pose.

\paragraph{Version History and Inconsistencies.}
The official definition of $R_\text{w}$ evolved across versions of the BOP-Distrib paper~\cite{meden2026bopdistrib}:
\begin{center}
\small
\setlength{\tabcolsep}{4pt}
\begin{tabular}{@{}lll@{}}
\toprule
Version & Date & Formulation \\
\midrule
arXiv v1--v2 & Aug--Nov 2024 & Eq.~7: $\max(p, 1/\lvert\mathcal{G}\rvert)$ \\
arXiv v3--v4 & May 2025--Jan 2026 & Eq.~8: $\min(p, 1/\lvert\mathcal{G}\rvert)$ \\
\bottomrule
\end{tabular}
\end{center}
Despite these formula changes, the numerical baseline results remained identical from v2 to v4. Furthermore, BOP-Distrib++~\cite{meden2026bopdistribpp} (Eq.~16) and the official evaluation toolkit (\url{https://github.com/CEA-LIST/bop_distrib_toolkit}) implement $R_\text{w}$, and fall back to $R_\text{cov}$ only when no probabilities are given.

\paragraph{Why Published Numbers Require $R_\text{cov}$.}
Methods like LiePose~\cite{hsiao2024ambiguity} output unweighted samples, which BOP-Distrib treats as uniform weights ($p_i = 1/N$). With $N \ge 2$ samples, every estimate has $p_i \le 1/2$. 
Thus, for single-pose instances ($\lvert\mathcal{G}\rvert = 1$), $R_\text{w}$ caps recall at $0.5$. 
Given that $35\%$ of instances in the T-LESS test set have a single valid pose, the maximum possible global $R_\text{w}$ cannot exceed $0.83$ even under perfect predictions. 
However, LiePose achieves an MPD recall of $0.895$ ($0.906$ with real training data), strictly violating this theoretical upper bound. These values therefore cannot follow Eq.~8; they are consistent with $R_\text{cov}$, which the BOP-Distrib authors confirmed to us in personal communication.

\paragraph{What We Report.}
To ensure a fair and consistent comparison with published baselines, we report $R_\text{cov}$ throughout \cref{tab:bopdistrib_pr_main}. 
Additionally, $R_\text{w}$ is fundamentally ill-suited for evaluating fine-grained distributions: as demonstrated in \Cref{tab:sm_bopdistrib_pr}, merging the same draws into finer modes ($128$ draws at a merge radius of $0.025$ instead of $0.1$ diameters) lowers $R_\text{w}$ due to lower per-mode probabilities, while $R_\text{cov}$ rises as more ground-truth poses receive a nearby estimate.
\section{Detailed runtime}
\label{sm:runtime}
\Cref{tab:sm_pipeline_speed} reports the per-stage timings underlying \cref{fig:pipeline_speed} in the main paper. The backbone executes once per crop, whereas the denoiser processes all draws of a crop in a single batch, scaling with the number of draws and dominating runtime across configurations. \ac{PnP} is solved across draws using parallel CPU threads, and silhouette verification renders all draws for a crop in a single frame.

\begin{table}[t]
\centering\footnotesize
\caption{\textbf{Inference time per crop by pipeline stage} in ms: the values behind \cref{fig:pipeline_speed} of the main paper. RTX 3090, IC-BIN object $1$ model, $6$ Heun steps ($11$ network evaluations, all draws of a crop in one batch), mean over $50$ crops after $5$ warm-up crops.}
\label{tab:sm_pipeline_speed}
\setlength{\tabcolsep}{4pt}
\begin{tabular}{@{}lrrrr@{}}
\toprule
& \multicolumn{2}{c}{Single pose} & \multicolumn{2}{c}{Distribution, RGB} \\
\cmidrule(lr){2-3}\cmidrule(l){4-5}
Stage & RGB & RGB-D & $32$ draws & $128$ draws \\
\midrule
Crop extraction & $1.4$ & $1.4$ & $1.4$ & $1.4$ \\
Backbone (DINOv3) & $10.6$ & $10.6$ & $10.7$ & $10.4$ \\
Denoiser ($6$ Heun steps) & $90.8$ & $90.8$ & $260.7$ & $960.2$ \\
\quad per network evaluation & $8.3$ & $8.3$ & $23.7$ & $87.3$ \\
\ac{PnP} & $7.9$ & $7.9$ & $18.4$ & $67.9$ \\
Silhouette check & $2.1$ & $2.1$ & $3.4$ & $11.9$ \\
Mode merging & -- & -- & $2.0$ & $24.5$ \\
Depth: shift along the ray & -- & $14.4$ & -- & -- \\
Depth: ICP & -- & $37.5$ & -- & -- \\
\midrule
Total & $112.8$ & $164.7$ & $296.7$ & $1076.3$ \\
\bottomrule
\end{tabular}
\end{table}

\begin{figure*}[t]
  \centering
  \begin{minipage}[t]{0.245\textwidth}\centering
  \includegraphics[width=\linewidth,height=0.75\linewidth]{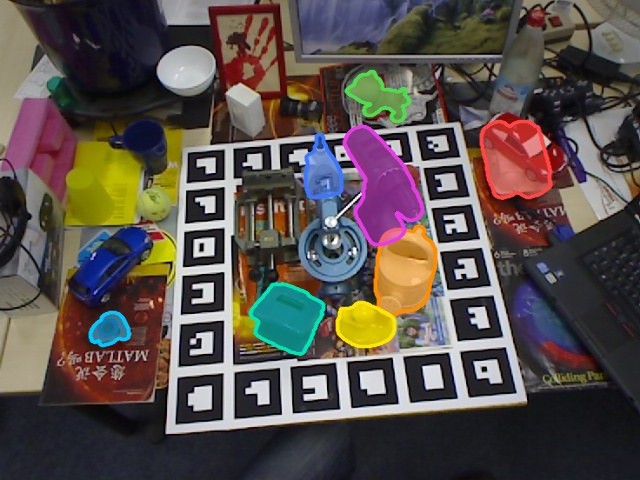}\\[-1pt]
  {\scriptsize LM-O}\end{minipage}\hfill
  \begin{minipage}[t]{0.245\textwidth}\centering
  \includegraphics[width=\linewidth,height=0.75\linewidth]{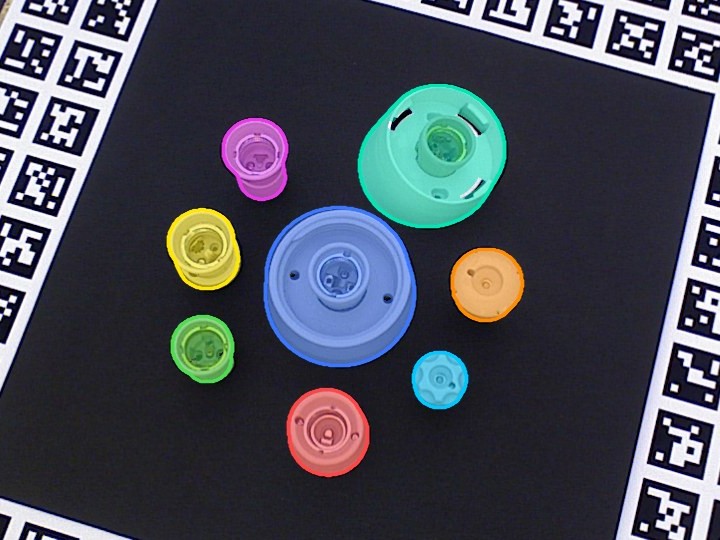}\\[-1pt]
  {\scriptsize T-LESS}\end{minipage}\hfill
  \begin{minipage}[t]{0.245\textwidth}\centering
  \includegraphics[width=\linewidth,height=0.75\linewidth]{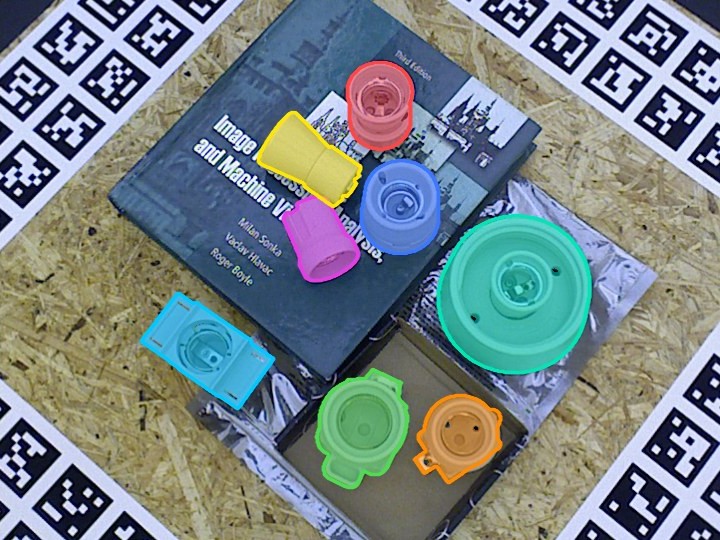}\\[-1pt]
  {\scriptsize T-LESS}\end{minipage}\hfill
  \begin{minipage}[t]{0.245\textwidth}\centering
  \includegraphics[width=\linewidth,height=0.75\linewidth]{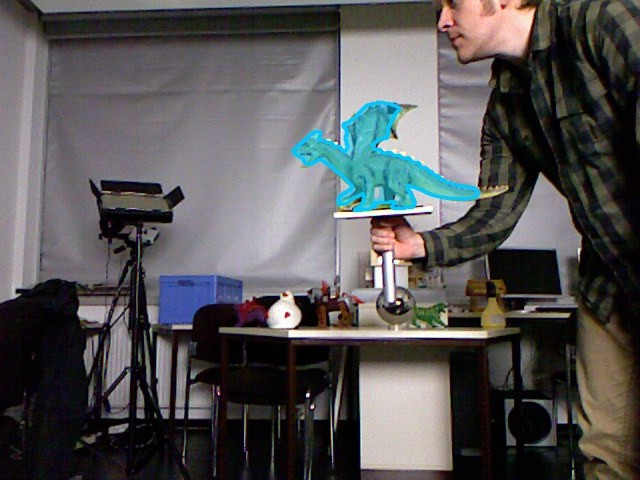}\\[-1pt]
  {\scriptsize TUD-L}\end{minipage}\\[3pt]
  \begin{minipage}[t]{0.245\textwidth}\centering
  \includegraphics[width=\linewidth,height=0.75\linewidth]{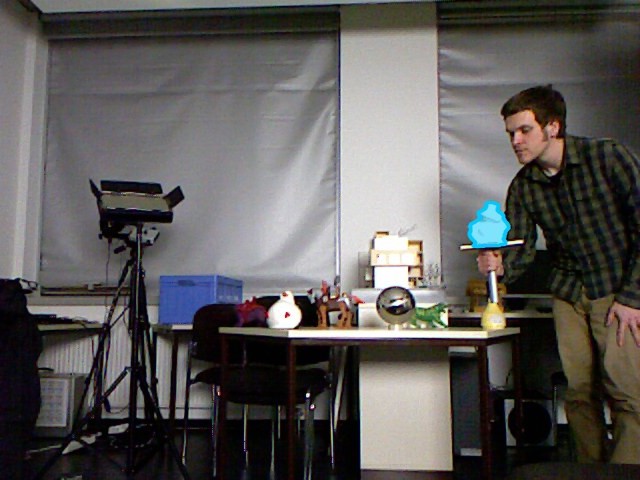}\\[-1pt]
  {\scriptsize TUD-L}\end{minipage}\hfill
  \begin{minipage}[t]{0.245\textwidth}\centering
  \includegraphics[width=\linewidth,height=0.75\linewidth]{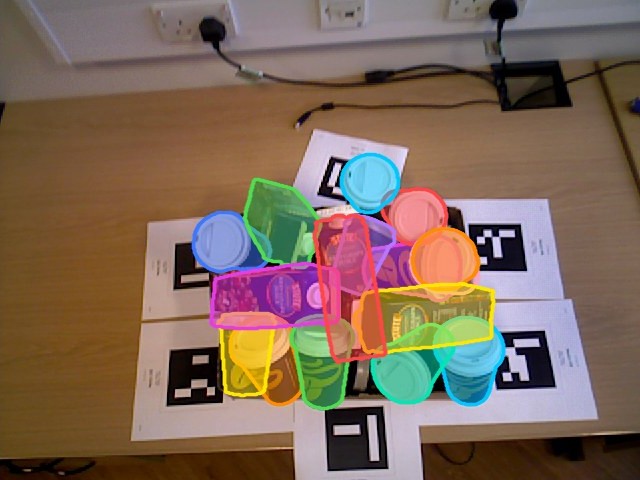}\\[-1pt]
  {\scriptsize IC-BIN}\end{minipage}\hfill
  \begin{minipage}[t]{0.245\textwidth}\centering
  \includegraphics[width=\linewidth,height=0.75\linewidth]{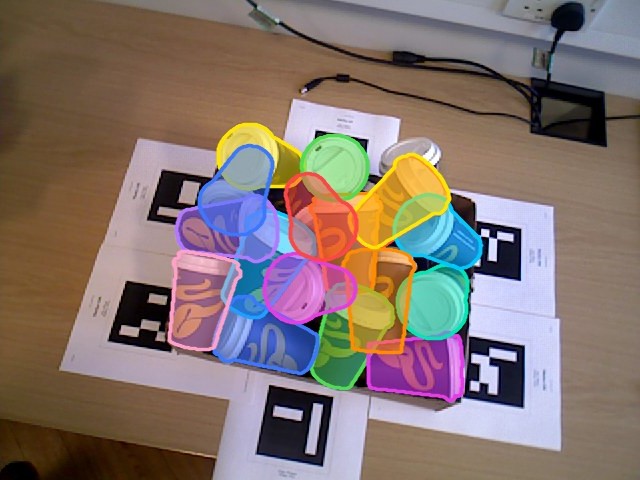}\\[-1pt]
  {\scriptsize IC-BIN}\end{minipage}\hfill
  \begin{minipage}[t]{0.245\textwidth}\centering
  \includegraphics[width=\linewidth,height=0.75\linewidth]{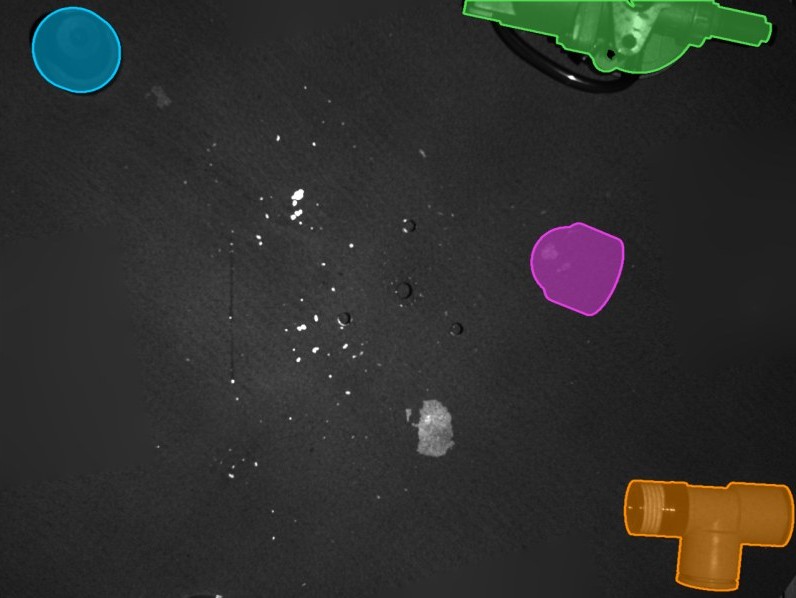}\\[-1pt]
  {\scriptsize ITODD}\end{minipage}\\[3pt]
  \begin{minipage}[t]{0.245\textwidth}\centering
  \includegraphics[width=\linewidth,height=0.75\linewidth]{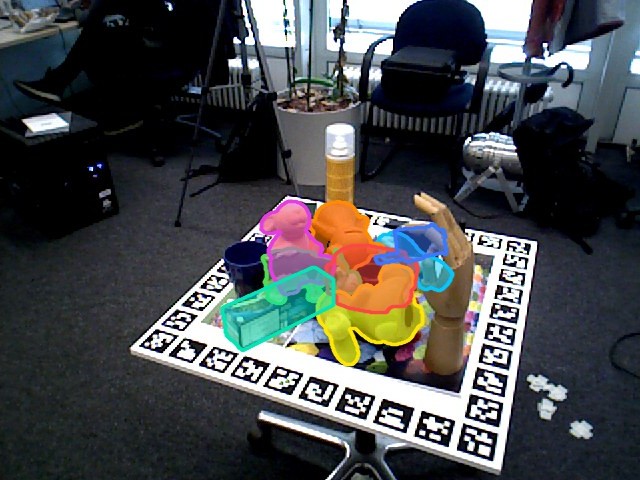}\\[-1pt]
  {\scriptsize HB}\end{minipage}\hfill
  \begin{minipage}[t]{0.245\textwidth}\centering
  \includegraphics[width=\linewidth,height=0.75\linewidth]{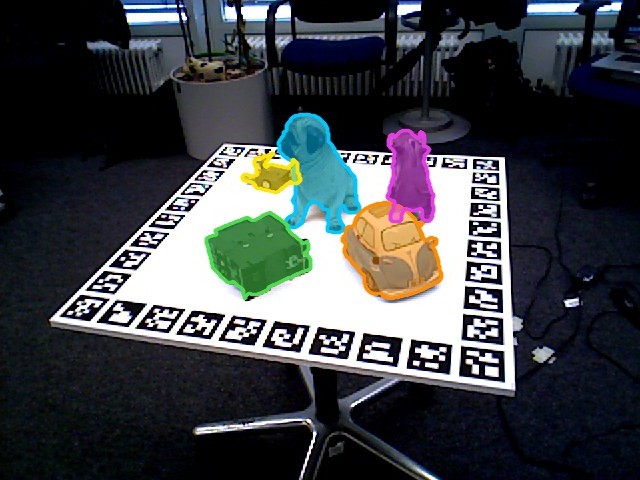}\\[-1pt]
  {\scriptsize HB}\end{minipage}\hfill
  \begin{minipage}[t]{0.245\textwidth}\centering
  \includegraphics[width=\linewidth,height=0.75\linewidth]{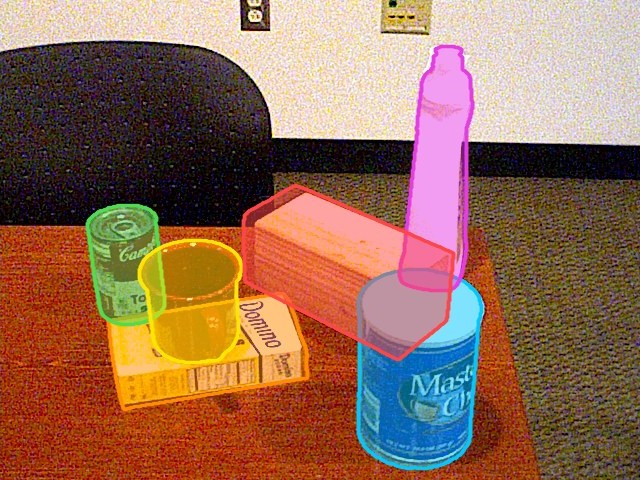}\\[-1pt]
  {\scriptsize YCB-V}\end{minipage}\hfill
  \begin{minipage}[t]{0.245\textwidth}\centering
  \includegraphics[width=\linewidth,height=0.75\linewidth]{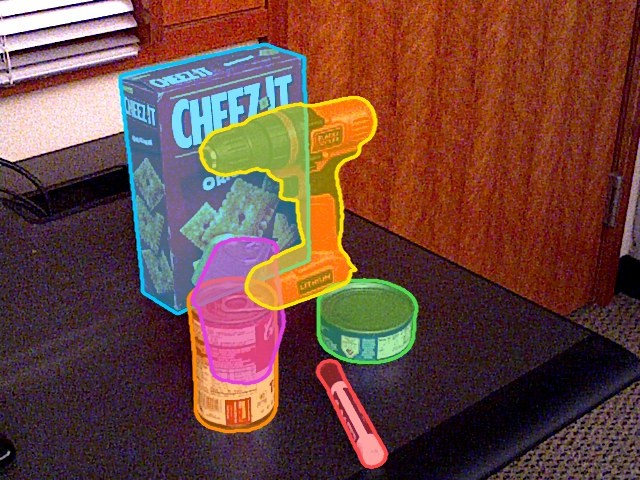}\\[-1pt]
  {\scriptsize YCB-V}\end{minipage}
  \caption{\textbf{Single-pose estimates on the seven BOP-core datasets.} RGB only, BOP default
  detections, one network per object (PBR training; PBR$+$real for T-LESS, TUD-L and YCB-V). Each
  object is drawn at its estimated pose in its own color. Images: per dataset, the test images (of
  different scenes) with the most target objects; LM-O and ITODD have a single test scene, and
  ITODD is grayscale.}
  \label{fig:sm_bop_qualitative}
\end{figure*}

\section{Qualitative results on the BOP datasets}
\label{sm:bop_qualitative}

\Cref{fig:sm_bop_qualitative} shows single-pose estimates on test images of all seven BOP-core
datasets: every target object of the image is estimated from its BOP default detection with the
setting of the BOP evaluation (RGB, $8$ draws, $6$ Heun steps, the draw with the most PnP inliers)
and drawn at its estimated pose.

\section{SYMBOP}
\label{sm:symbop}

\begin{figure}[t]
  \centering
  \includegraphics[width=0.9\linewidth]{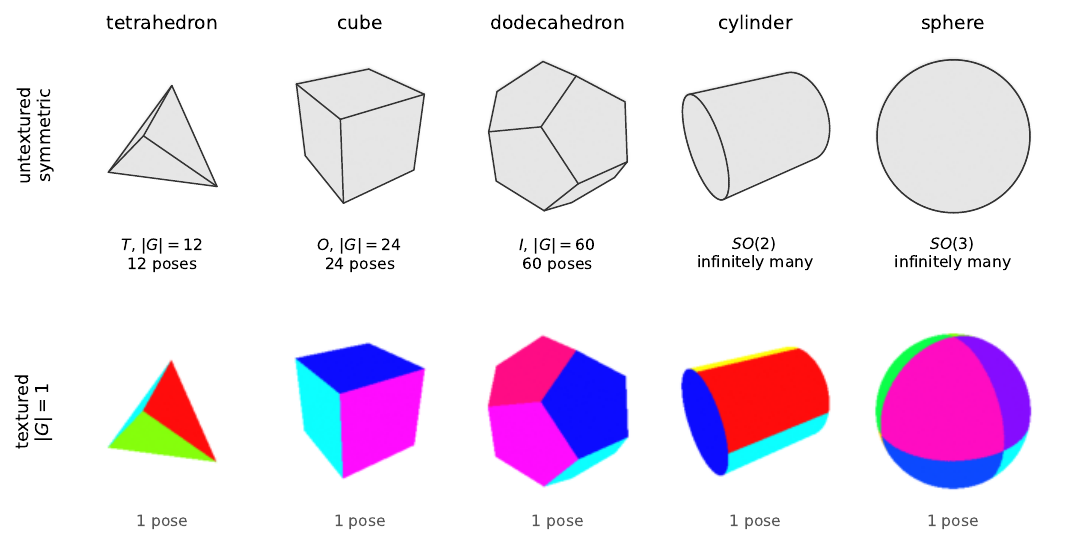}
  \caption{\textbf{Overview of SYMBOP shapes.} Each shape is rendered in a uniform white finish (exact geometric symmetry) and a colored finish (identical geometry with symmetry broken by appearance), isolating the effect of geometric ambiguity.}
  \label{fig:sm_symbop_shapes}
\end{figure}

We designed a synthetic benchmark called SYMBOP, designed to disentangle geometric symmetry from symmetry-breaking appearance cues (\Cref{fig:sm_symbop_shapes}). Each object is rendered in two variants with identical geometry: a uniform white finish, preserving exact geometric symmetry and admitting multiple valid poses, and a colored finish, where per-face colors break the symmetry. Symmetry group orders range from $|G|{=}1$ to continuous groups. Crucially, we train an independent network per object for $20$k steps on synthetic renders without symmetry annotations under identical training setups—ensuring any differences between the white and colored posteriors stem purely from object appearance rather than training discrepancies.

\begin{figure*}[p]
  \centering
  \includegraphics[width=0.8\linewidth]{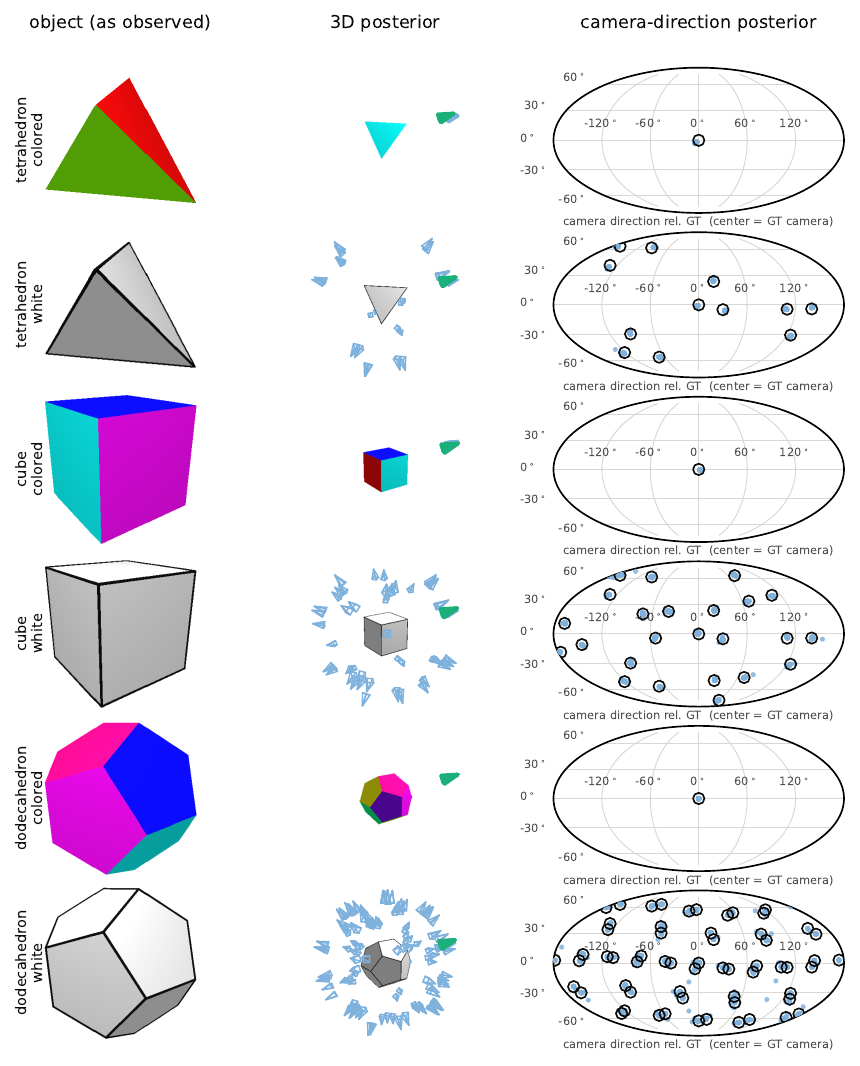}
  \caption{\textbf{SYMBOP posteriors under discrete symmetry.} Results are shown across inference steps (left to right), with symmetry group order increasing from top to bottom ($|G|{=}12, 24, 60$). Each shape is shown in its colored variant (top) above its white variant (bottom). \textit{Object (as observed)}: the input image. \textit{3D posterior}: the object overlaid with the ground-truth camera (green) and frustums of all accepted pose samples, which distribute across equivalent viewpoints under symmetry. \textit{Camera-direction posterior}: an equal-area projection of the sampled camera directions relative to the ground truth, with circles denoting valid symmetry modes. Both posterior panels visualize samples from a single input observation rather than aggregated statistics.}
  \label{fig:sm_symbop_discrete}
\end{figure*}

\begin{figure*}[p]
  \centering
  \includegraphics[width=0.85\linewidth]{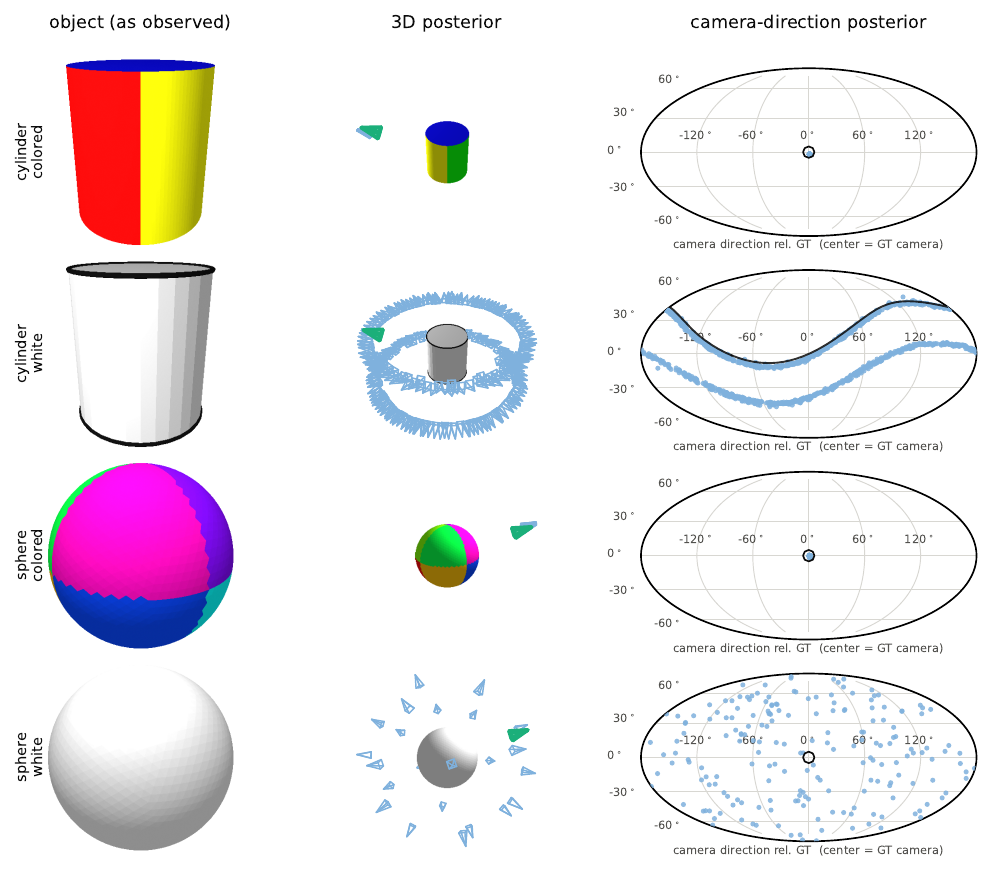}
  \caption{\textbf{SYMBOP posteriors under continuous symmetry.} Continuing from \Cref{fig:sm_symbop_discrete} with the same panel layout, these cases feature continuous symmetry groups where valid poses form a continuous manifold (e.g., a circle) rather than a finite set. Also included is the white sphere, which lacks any observable orientation cues.}
  \label{fig:sm_symbop_cont}
\end{figure*}

\Cref{fig:sm_symbop_discrete,fig:sm_symbop_cont} visualize the predicted pose posteriors across all shapes. For colored variants, the predicted samples collapse onto a single valid camera viewpoint. For white variants, the posteriors capture the full set of geometrically indistinguishable viewpoints---such as the $12$ discrete modes of the tetrahedron, or the continuous ring and axial flip of the cylinder.

\paragraph{Heun-step sweep.}
While the IC-BIN Heun-step sweep and discussion are presented in the main paper (\cref{tab:steps}, \cref{sec:exp_sampling}), IC-BIN involves minimal symmetry (one object with a single discrete symmetry and another with none). \Cref{tab:sm_symbop_steps} evaluates the step sweep on SYMBOP, where valid poses are known across geometric primitives. With a single step from pure noise on white shapes, predicted coordinates drift off the surface and the filter rejects all draws except on the cylinder ($12\%$ retained). Two steps pull predictions back toward the surface and recover most draws retained at six steps across all white shapes. On colored variants, where appearance breaks the symmetry, most draws are already retained at one step. Thus, strong one-step performance on IC-BIN does not imply sufficiency under strong symmetry, whereas two steps remain reliable across both regimes.

\begin{table}[t]
\centering\footnotesize
\caption{\textbf{SYMBOP at $1$, $2$ and $6$ Heun steps.} Distance of the predicted coordinates to the mesh surface (median, ${\times}10^{-3}$ of the object's bounding-sphere radius) and share of draws passing the silhouette and inlier filter. $12$ views, $32$ draws per view. Networks trained for $20$k steps.}
\label{tab:sm_symbop_steps}
\setlength{\tabcolsep}{4pt}
\begin{tabular}{@{}llrrrrrr@{}}
\toprule
& & \multicolumn{3}{c}{Surface distance} & \multicolumn{3}{c}{Kept [\%]} \\
\cmidrule(lr){3-5}\cmidrule(l){6-8}
Shape & Finish & 1 & 2 & 6 & 1 & 2 & 6 \\
\midrule
Tetrahedron & white & 141 & 8 & 7 & 0 & 52 & 56 \\
 & colored & 5 & 4 & 4 & 83 & 91 & 91 \\
Cube & white & 198 & 5 & 4 & 0 & 39 & 48 \\
 & colored & 5 & 4 & 4 & 74 & 84 & 84 \\
Dodecahedron & white & 210 & 9 & 5 & 0 & 40 & 52 \\
 & colored & 5 & 5 & 5 & 100 & 100 & 100 \\
Cylinder & white & 45 & 6 & 5 & 12 & 45 & 48 \\
 & colored & 6 & 5 & 5 & 75 & 83 & 83 \\
Sphere & white & 259 & 6 & 5 & 0 & 39 & 49 \\
 & colored & 5 & 5 & 5 & 100 & 100 & 100 \\
\bottomrule
\end{tabular}
\end{table}

\end{document}